\documentclass[10pt,twocolumn,letterpaper]{article}

\usepackage[pagenumbers]{cvpr}
\usepackage{multirow}

\usepackage{listings}
\usepackage{tcolorbox}
\tcbuselibrary{breakable,skins,listings}
\newtcblisting{paperprompt}[1]{
  enhanced,breakable,listing only,
  title={#1},title after break={#1\ (continued)},
  colback=black!2,colframe=black!25,colbacktitle=black!7,coltitle=black,
  fonttitle=\small\bfseries,boxrule=0.4pt,arc=2pt,
  left=8pt,right=8pt,top=6pt,bottom=6pt,
  before skip=10pt,after skip=10pt,
  listing options={basicstyle=\ttfamily\footnotesize,columns=fullflexible,
    breaklines=true,breakatwhitespace=true,keepspaces=true,
    showstringspaces=false,numbers=none,tabsize=2}
}

\definecolor{cvprblue}{rgb}{0.21,0.49,0.74}

\usepackage[pagebackref,breaklinks,colorlinks,allcolors=cvprblue]{hyperref}

\title{\method: An MLLM-Guided Policy for Tactile-Informed Manipulation Beyond Demonstrations}

\author{%
Chang Su$^{1,4}$\quad Shuhe Huang$^{1}$\quad Zeyu Xia$^{1}$\quad Xiaolong Liu$^{1}$\quad Ranyi Yu$^{1,4}$\\
Dangdang Li$^{5}$\quad Chenyang Guo$^{4}$\quad Yifei Zhan$^{4}$\quad Hang Su$^{1}$\quad Daolin Ma$^{2,3,*}$\quad Jun Zhu$^{1,*}$\\
{\small $^{1}$Dept. of Comp. Sci. \& Techn., Tsinghua-Bosch Joint Center for ML, Tsinghua University}\\
{\small $^{2}$School of Ocean \& Civil Engineering, Shanghai Jiao Tong University, Shanghai 200240, China}\\
{\small $^{3}$Xense Robotics\qquad $^{4}$Li Auto Inc.\qquad $^{5}$AstrAlive Intelligence}\\
{\footnotesize\ttfamily \{su-c24,huangshu22,xia-zy25,yry24\}@mails.tsinghua.edu.cn\quad xlong-liu@mail.tsinghua.edu.cn}\\
{\footnotesize\ttfamily lidangdang@xy-robot.tech\quad \{guochenyang1,zhanyifei\}@lixiang.com}\\
{\footnotesize\ttfamily \{suhangss,dcszj\}@tsinghua.edu.cn\quad daolinma@sjtu.edu.cn}%
}

\newcommand{\method}{\textsc{Tandem}\xspace}

\begin{document}
\maketitle
  \begingroup
  \renewcommand{\thefootnote}{\fnsymbol{footnote}}
  \footnotetext[1]{Corresponding authors.}
  \endgroup
\begin{abstract}
General-purpose multimodal large language models (MLLMs) offer spatial reasoning for manipulation beyond task demonstrations, unlocking new opportunities to generalize the fine-grained control capabilities of learned tactile policies.
However, combining these capabilities requires resolving two challenges: direct MLLM corrections can introduce configurations unfamiliar to the execution policy, and high-level spatial guidance leaves contact-dependent actions unspecified.
We introduce \textup{\method}, an MLLM-guided policy that aligns high-level guidance with learned manipulation skills and refines its execution through tactile feedback.
Our goal-conditioned coordination mechanism enables the execution model to adapt MLLM-generated end-effector goals according to their confidence and its learned manipulation skills.
To ground this guidance in physical contact, we jointly predict actions and future contact changes, using tactile feedback to refine actions as contact evolves.
Across five tactile-dependent real-world tasks involving fragile objects, liquids, and tools, \textup{\method} achieves 58\% average success under out-of-distribution conditions, compared with 32\% for direct MLLM control and 2\% for the strongest non-MLLM baseline.
It also achieves the highest average in-distribution success of 80\%, ranking first or jointly first on four of five tasks.
Ablation studies on fine-grained tool manipulation show that \textup{\method} achieves 60\% task success compared with 30\% for a propose-and-select strategy and 20\% for either model alone.
In fragile-object manipulation, online tactile feedback doubles task success from 40\% to 80\%.
\end{abstract}    
\section{Introduction}
\label{sec:intro}

Rapid advances in general-purpose multimodal large language models (MLLMs) bring powerful visual understanding, spatial reasoning, and physical priors to robotic manipulation, opening opportunities for fine-grained interaction~\cite{firoozi2025foundation}.
Realizing this potential requires translating scene-level judgments into precise physical actions that account for the contact information between the robot and the environment.
Tactile feedback reveals local forces, deformation, and contact changes that are difficult to determine from vision alone, providing essential information for adjusting motion during delicate interactions~\cite{li2020review}.
Combining the spatial reasoning of MLLMs with the contact-sensitive skills learned by tactile policies could help robots perform familiar tasks under conditions beyond those covered by demonstrations.

Existing approaches expose a complementary division between scene reasoning and contact-sensitive execution.
MLLM-based agents can translate visual observations and language instructions into robot commands~\cite{zhang2026unexpected,team2026systematically}, and recent approaches additionally provide tactile observations to general-purpose models~\cite{tanaka2026taczero,yang2026gpt}.
However, general-purpose MLLMs struggle to translate tactile feedback into the precise motion and grip adjustments required for fine-grained manipulation.
Their general-purpose visual-language training provides limited supervision linking tactile signals to physical contact states~\cite{fu2024touch,yu2024octopi}, making it difficult to determine from tactile feedback whether a grasp needs tightening, repositioning, or release.
In contrast, learned tactile policies acquire contact-sensitive manipulation skills directly from interaction data~\cite{calandra2018more,huang20243d,huang2025tactile,yuan2026ftp}.
Nevertheless, these policies exhibit limited generalization beyond the conditions covered by demonstrations. 
Their training objectives prioritize matching demonstrated actions, which can be achieved by exploiting correlations within the training data~\cite{de2019causal}. 
When demonstrations cover a narrow range of scenes, accurate action prediction may therefore require little spatial reasoning, limiting the policy’s ability to adapt its behavior under scene changes.
These complementary limitations lead to our central research question: \textit{How can an MLLM correct a tactile policy’s spatial errors while preserving the contact-sensitive skills it has learned from interaction?}

Coordinating a general-purpose MLLM with a tactile execution model requires resolving two challenges.
\textbf{First, aligning MLLM guidance with learned manipulation skills.}
MLLM-generated actions can differ substantially from the behaviors learned by the execution policy, particularly in grasp poses and motion patterns.
This mismatch becomes critical in hybrid systems where the MLLM directly corrects the policy's proposed actions~\cite{zhang2026unexpected}.
Such corrections can lack the precision required for delicate interactions and leave the policy in configurations rarely encountered in demonstrations~\cite{ross2011reduction}.
The challenge is therefore to incorporate MLLM corrections into action generation while preserving the execution policy's precision and its ability to complete subsequent steps.
\textbf{Second, grounding high-level guidance in tactile-informed actions.}
MLLM guidance expresses spatial intent but leaves the contact-dependent details of execution unspecified.
A target pose constrains where the robot should move, while the trajectory and gripper commands needed to reach it depend on how contact develops.
Visually similar configurations can conceal different contact forces, deformation, and grasp stability, requiring different actions even under the same guidance.
Bridging this gap requires the execution model to connect tactile observations to physical contact states and use that information to refine guided action generation.

To address these challenges, we introduce \method, a framework for \emph{\textbf{T}actile-\textbf{A}ware Actio\textbf{n} Generation with MLLM-Coor\textbf{d}inated \textbf{E}xecution for Fine-Grained \textbf{M}anipulation}.
We first propose \textbf{goal-conditioned model coordination} to align MLLM guidance with learned manipulation skills.
The MLLM provides end-effector targets and confidence, while the execution model translates these corrections into grasp poses and trajectories consistent with its learned behavior.
We train this alignment by adding confidence-dependent noise to demonstration-derived goals and reconstructing the ground-truth actions, teaching the model to interpret imprecise guidance through its manipulation priors.
We further leverage direct MLLM control for positioning and recovery, enabling the robot to reach or return to configurations where the learned manipulation skills can be effectively applied.
We then introduce \textbf{tactile refinement of guided execution} to determine the contact-sensitive actions left unspecified by spatial guidance.
By coupling action generation with future contact prediction, we train the execution model to associate its actions with their physical consequences.
Together with tactile feedback, this coupling enables the model to refine goal-conditioned trajectories and gripper commands according to evolving contact conditions.

We evaluate \method on five real-world fine-grained manipulation tasks spanning fragile-object handling, liquid handling, and tool use under both in-distribution (ID) and out-of-distribution (OOD) conditions.
Across OOD settings with changes in object poses, layouts, container appearance, or load, \method achieves 58\% average task success, compared with 2\% for the strongest non-MLLM baseline and 32\% for direct MLLM control.
Under ID conditions, \method achieves the highest average success rate of 80\%, ranking first or jointly first on four of the five tasks.
Ablation studies further demonstrate how goal-conditioned coordination improves tool use and how tactile feedback helps protect fragile objects.
On the Tweezers task, goal-conditioned coordination doubles task success relative to a propose-and-select strategy and reduces tool slippage.
On the Chip Transfer task, restoring tactile feedback under MLLM guidance reduces the observed fracture rate from 40\% to 0\%.

Our main contributions are:
\begin{itemize}
    \item \textbf{Goal-Conditioned Model Coordination:} an EEF-goal interface trained with confidence-dependent target perturbations, enabling the execution model to interpret MLLM guidance through its learned manipulation skills.
    \item \textbf{Tactile Refinement of Guided Execution:} coupled tactile perception and action--contact prediction that refine goal-conditioned trajectories and gripper commands according to physical contact.
    \item \textbf{A real-robot evaluation across five fine-grained manipulation tasks}, with quantitative comparisons, mechanism-specific ablations, and case studies examining generalization and recovery.
\end{itemize}

\section{Related Works}
\label{sec:related}

\subsection{Tactile-Guided Manipulation}
Tactile and force feedback support contact-aware manipulation~\cite{li2020review}. Early work combines vision and touch for iterative grasp adjustment~\cite{calandra2018more}. 3D-ViTac~\cite{huang20243d} learns fine-grained manipulation using a shared 3D visuo-tactile representation.
Reactive Diffusion Policy (RDP)~\cite{xue2025reactive} combines slow trajectory generation with fast tactile feedback.
FoAR~\cite{he2025foar} fuses vision and force/torque feedback for reactive manipulation.
These approaches demonstrate the value of contact feedback for reactive execution and fine-grained interaction.
Recent work incorporates tactile feedback into vision-language-action models and generalist manipulation policies~\cite{yuan2026ftp,huang2025tactile,zhang2026tacvla,niu2026t,bi2026vla}, extending tactile-conditioned action generation beyond task-specific policies.
For example, FTP-1~\cite{yuan2026ftp} learns transferable tactile skills across heterogeneous sensors.
Tactile world action models further couple action generation with predictions of future visual and contact states~\cite{lou2026dream,wu2026tactile,team2026n_0}.
Dream-Tac~\cite{lou2026dream} jointly predicts actions, future visual observations, and tactile dynamics.
Our work studies how high-level goal guidance can adapt these contact-sensitive skills beyond task demonstrations while preserving tactile-informed execution.

\subsection{MLLM-Based Agentic Robotic Control}
MLLM-based agents connect language reasoning to robot control through generated programs~\cite{liang2023code}, as well as direct numerical actions~\cite{zhang2026unexpected}.
While these approaches enable flexible task interpretation, reliable fine-grained physical control remains challenging~\cite{zhang2026unexpected}.
Tactile-language models such as TVL~\cite{fu2024touch} and Octopi~\cite{yu2024octopi} connect tactile observations with language for physical-property reasoning. Recent studies also use tactile feedback for direct control: TacZero~\cite{tanaka2026taczero} guides real-world peg insertion with tactile feedback, while Yang et al.~\cite{yang2026gpt} demonstrate few-shot visuo-tactile manipulation in simulation.
A complementary direction grounds high-level reasoning in executable skills: SayCan~\cite{ahn2022can} selects skills using language and learned affordances, while later systems combine high-level reasoning with learned execution policies~\cite{shi2025hi,li2025hamster}.
More recently, the Galbot Team~\cite{team2026systematically} studies hybrid control in which a general-purpose model reviews policy proposals and intervenes to correct execution.
Their evaluation shows that such cooperation can improve task completion, but does not consistently preserve the successes of the standalone policy, highlighting the difficulty of turning high-level corrections into reliable physical execution.
Our work focuses on this coordination problem in contact-rich manipulation by conditioning tactile-informed action generation on scene-dependent high-level guidance.

\section{Problem Formulation and Challenges}
\label{sec:problem}

\subsection{Problem Formulation}
\label{sec:problem-formulation}

We study fine-grained manipulation beyond task demonstrations through coordination between a general-purpose MLLM and a tactile execution model.
Let $s_t$ denote the physical state at time $t$, including the robot configuration, object positions, and contact conditions.
The robot receives visual observations $I_t$ and tactile observations $\tau_t$, generated through their respective observation models:
\begin{equation}
    I_t \sim \mathcal O_I(\cdot \mid s_t),
    \qquad
    \tau_t \sim \mathcal O_\tau(\cdot \mid s_t).
\end{equation}
Given a language instruction $g$ and available context $C_t$, the complete system generates an action chunk
\begin{equation}
    A_t = (a_t,\ldots,a_{t+H-1})
    \sim \Pi(\cdot \mid g,I_{0:t},\tau_t,C_t),
\end{equation}
where $H$ is the prediction horizon and $\Pi$ denotes the overall manipulation system.
The context $C_t$ includes system instructions, available robot-state information, interaction history, and tool outputs.
Our objective is to leverage high-level reasoning to adapt manipulation behavior to novel task conditions beyond those covered by demonstrations while preserving contact-sensitive execution.

The tactile execution model learns action generation from human demonstrations.
Let $\mathcal D_{\mathrm{demo}}$ denote the distribution of demonstration tuples $(g,I_t,\tau_t,A_t^\star)$, where $A_t^\star$ is the demonstrated action chunk.
Without high-level guidance, the execution model generates actions as
\begin{equation}
    A_t \sim \pi_\theta(\cdot \mid g,I_t,\tau_t),
    \label{eq:system-formulation}
\end{equation}
and is trained through an action-learning objective:
\begin{equation}
    \theta^\star =
    \arg\min_\theta
    \mathbb E_{\mathcal D_{\mathrm{demo}}}
    \left[
        \mathcal L_{\mathrm{action}}
        (\theta;g,I_t,\tau_t,A_t^\star)
    \right].
\end{equation}
The general-purpose MLLM supplies scene-dependent guidance using the task instruction, visual history, and available context:
\begin{equation}
    u_t = F_{\mathrm{MLLM}}(g,I_{0:t},C_t),
    \label{eq:problem-llm-guidance}
\end{equation}
where $u_t$ is textual guidance describing the intended behavior.
For direct control, a motion-planning interface $\mathcal M$ converts textual guidance into a robot action sequence:
\begin{equation}
    A_t^{\mathrm{MLLM}} = \mathcal M(u_t).
\end{equation}
We denote the action distribution induced by this pathway by $\pi_{\mathrm{MLLM}}(A_t \mid g,I_{0:t},C_t)$.

\subsection{Challenges}
\label{sec:problem-challenges}

Coordinating an MLLM with a tactile execution model requires aligning high-level guidance with learned manipulation skills and grounding its execution in physical contact.

\paragraph{Aligning MLLM guidance with learned manipulation skills.}
Direct MLLM control can produce actions that differ substantially from those of the learned execution policy $\pi_\theta$. For the same task and current observation context, we summarize this mismatch as
\begin{equation}
    \Delta_t = d(\pi_{\mathrm{MLLM}},\pi_\theta),
    \label{eq:action-distribution-mismatch}
\end{equation}
where $d$ measures discrepancy between the conditional action distributions defined above, with their conditioning arguments omitted for brevity.
In our observations, direct MLLM control often favors canonical orientations, rounded target coordinates, and large positional corrections, whereas human demonstrations contain task-adapted grasp poses and gradual adjustments.

These differences matter in fine-grained manipulation, where small changes in motion, orientation, or gripper opening can disrupt contact. Through human demonstrations, the tactile policy learns to coordinate these adjustments as contact evolves. Even when the MLLM identifies the correct spatial target, its direct corrections may lack the precision needed to sustain that contact.

A direct correction can also achieve its immediate goal yet leave the tactile policy in an unfamiliar state for the next step.
In a propose-and-select scheme, the MLLM either accepts the policy's proposed action chunk $A_t^\theta$ or substitutes its own $A_t^{\mathrm{MLLM}}$. From the same initial state $s_t$, the two choices induce the following transitions:
\begin{equation}
    \begin{aligned}
        s_{t+H}^{\theta} &\sim P_H(\cdot\mid s_t,A_t^\theta),\\
        s_{t+H}^{\mathrm{MLLM}} &\sim P_H(\cdot\mid s_t,A_t^{\mathrm{MLLM}}),
    \end{aligned}
    \label{eq:intervention-state-shift}
\end{equation}
where $P_H$ denotes the environment's transition distribution over an action chunk.
If the resulting grasp in $s_{t+H}^{\mathrm{MLLM}}$ is rare in the demonstration distribution $\mathcal D_{\mathrm{demo}}$, the policy has had little supervision on how to complete the remaining steps from that grasp.

\begin{figure}[t]
    \centering
    \includegraphics[width=\linewidth]{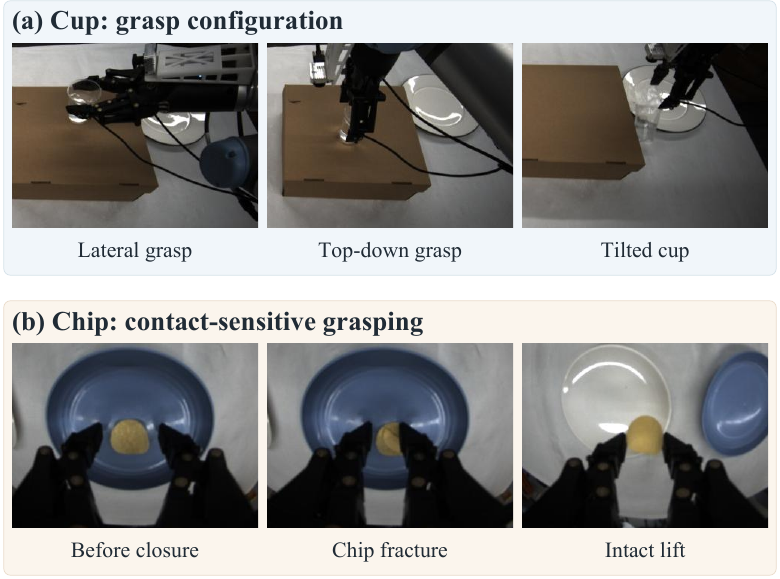}
    \caption{Motivating case studies. Top: the demonstrated lateral grasp, a top-down grasp introduced by direct MLLM intervention, and the resulting unstable cup placement. Bottom: the chip fractures during gripper closure under direct MLLM control, whereas tactile-informed execution lifts it intact.}
    \label{fig:coordination-failures}
\end{figure}

The cup-transfer case illustrates how a single grasp decision can compromise both grasp stability and subsequent placement (Fig.~\ref{fig:coordination-failures}, top row).
The execution model's demonstrations favor a lateral grasp (left).
Direct MLLM intervention instead introduces a top-down grasp (middle), limiting contact to the cup's rim and making it prone to slipping during transport.
To release the cup safely, the robot must determine when the plate supports it. The cup's transparency makes this difficult for the MLLM to judge visually. Returning control to the tactile policy offers little help. From this unfamiliar grasp, the policy struggles to recognize the contact cues it learned from demonstrations of side grasps.
The cup tilts during placement on the plate, spilling water (right).
The challenge is to correct the robot's motion while preserving the precision of the learned policy and its ability to carry out subsequent steps.

\paragraph{Grounding high-level guidance in tactile-informed actions.}
High-level guidance specifies the intended spatial outcome, while the actions required to achieve it depend on the physical contact established during execution.
Visual observations can leave contact force, local deformation, and grasp stability ambiguous.
Even with the same instruction, visual observation, and spatial guidance, the distribution of action chunks that lead to successful execution can differ across tactile observations:
\begin{equation}
    p(A_t\mid g,I_t,u_t,\tau_t^{(1)})
    \neq
    p(A_t\mid g,I_t,u_t,\tau_t^{(2)}).
\end{equation}

The chip-transfer task requires sufficient grip to lift the chip without fracturing it (Fig.~\ref{fig:coordination-failures}, bottom row).
Visually similar grasps can call for different adjustments.
If tactile feedback indicates insufficient contact, the gripper should close further to prevent slippage.
If it indicates high local pressure, the gripper should stop closing to avoid fracture.
In our observations, direct MLLM control reaches the chip but breaks it during closure (left and middle), whereas tactile-informed execution lifts it intact (right).
The challenge is to learn how tactile signals reflect contact conditions and how those conditions should shape the actions used to achieve the same spatial goal.

Together, the two challenges motivate a guided tactile execution model:
\begin{equation}
    \boxed{
        A_t \sim
        \pi_\theta(\cdot \mid g,I_t,\tau_t,u_t).
    }
    \label{eq:problem-guided-execution}
\end{equation}
High-level guidance $u_t$ redirects the intended behavior, while tactile observations $\tau_t$ inform the contact-sensitive actions used to realize it.
The execution model interprets both through its learned manipulation skills.
Sec.~\ref{sec:method} presents the coordination interface, training mechanism, and tactile action-generation architecture that implement this formulation.

\section{Method}
\label{sec:method}
\subsection{Overview}
\label{sec:method-overview}

\begin{figure*}[t]
    \centering
    \includegraphics[width=\textwidth]{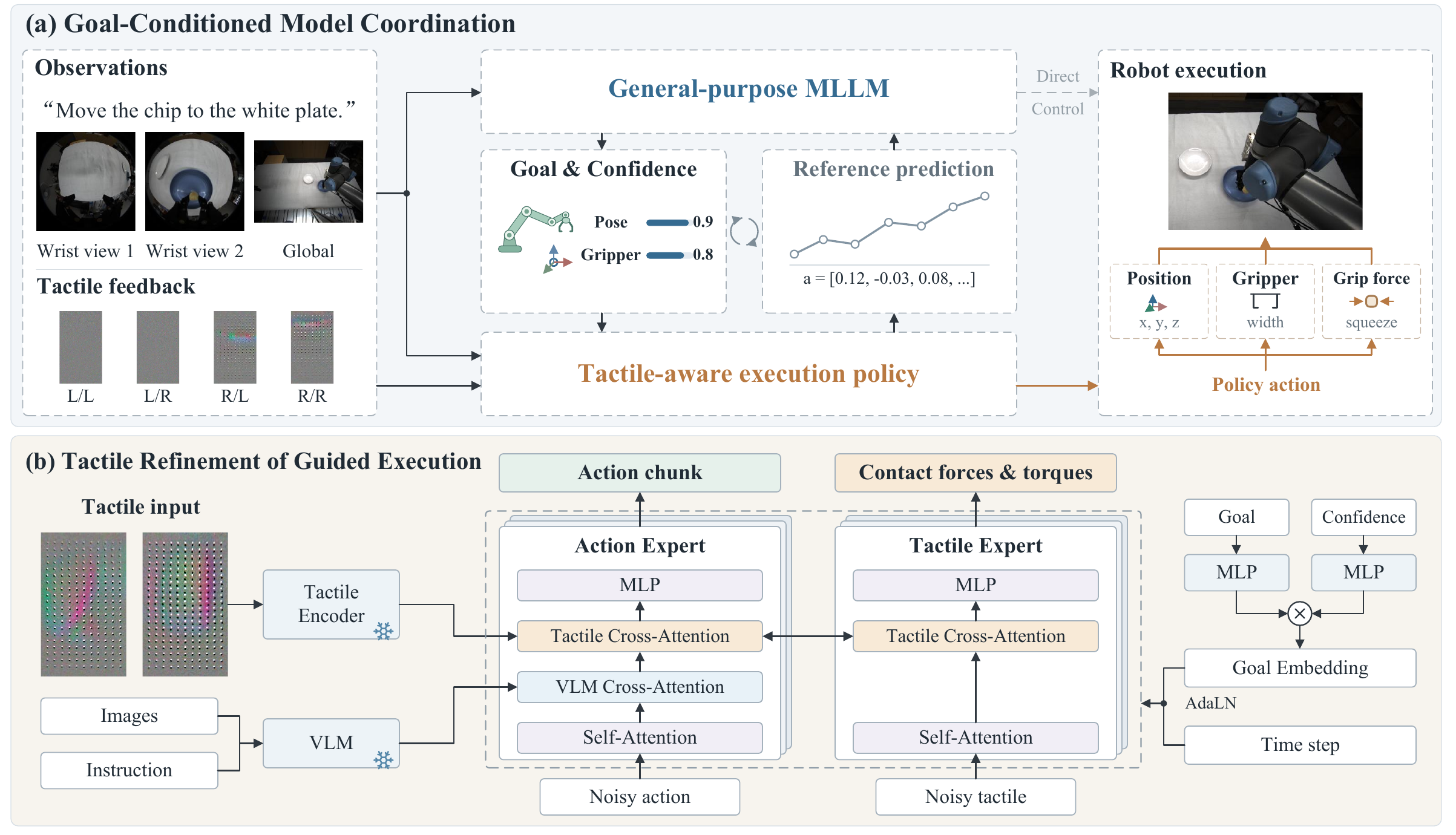}
    \caption{Overview of \method. (a) Goal-Conditioned Model Coordination: the MLLM provides a goal and confidence from visual observations, instructions, and a reference trajectory. Tactile execution generates fine-grained actions; direct control supports coarse motion and recovery. (b) Tactile Refinement of Guided Execution: coupled action and contact-prediction branches integrate VLM and tactile features, conditioned on goal embeddings and a shared denoising timestep. Forward computation proceeds bottom to top.}
    \label{fig:method-overview}
\end{figure*}

We introduce \method, a framework for tactile-aware action generation with MLLM-coordinated execution for fine-grained manipulation (Fig.~\ref{fig:method-overview}).
Our central idea is to let the MLLM determine the intended spatial outcome and let the tactile execution model determine how to achieve it through learned manipulation skills and current contact feedback.

\textbf{Goal-Conditioned Model Coordination} enables the MLLM to correct the execution model's proposed behavior.
The execution model first generates a reference action chunk, which the MLLM examines alongside visual observations and the task instruction.
When a correction is needed, the MLLM specifies an end-effector target and its associated confidence.
The execution model incorporates the target through a learned confidence gate and generates a new action chunk.
This allows the MLLM to redirect motion while preserving the execution model's learned manipulation skills.

\textbf{Tactile Refinement of Guided Execution} integrates tactile perception and contact prediction into goal-conditioned action generation.
An Action Expert generates robot actions, while a Tactile Expert predicts future contact forces and torques.
The two experts exchange information through bidirectional cross-attention, and tactile image features provide the Action Expert with current contact observations.
Together, these mechanisms enable the execution model to adjust motion and grip according to physical contact while pursuing the intended spatial outcome.

\subsection{Goal-Conditioned Model Coordination}
\label{sec:method-coordination}

\paragraph{Context-aware MLLM guidance.}
To decide whether and how to intervene, the MLLM reviews the execution model's proposed motion.
We first generate a reference action chunk without an MLLM goal,
\begin{equation}
    \widetilde A_t\sim\pi_\theta(\cdot\mid g,I_t,\tau_t),
    \label{eq:reference-action-chunk}
\end{equation}
and include its downsampled trajectory in the context $C_t$ defined in Sec.~\ref{sec:problem-formulation}.
Given $C_t$, the instruction $g$, and visual history $I_{0:t}$ from both wrist cameras and a global camera, the MLLM selects an execution mode through its response $u_t$ in Eq.~\ref{eq:problem-llm-guidance}.
The robot executes the corresponding action chunk:
\begin{equation}
    A_t = \begin{cases}
        \widetilde A_t, & \text{Accept},\\
        A_t^{\mathrm{guided}}, & \text{Guide},\\
        \mathcal M(u_t), & \text{Direct}.
    \end{cases}
    \label{eq:coordination-goal}
\end{equation}
\emph{Accept} executes the proposal unchanged.
\emph{Guide} asks the same policy to regenerate the chunk under a corrected spatial target.
\emph{Direct} uses the motion-planning interface $\mathcal M$ for positioning, transport, or recovery, after which the tactile policy can resume fine manipulation.

\paragraph{Goal-conditioned execution.}
In \emph{Guide} mode, the MLLM specifies an EEF target $q_t^{\mathrm{goal}}$ and a confidence $c_t$ indicating its expected precision.
We encode the EEF target with an MLP and use confidence to gate its contribution:
\begin{equation}
\begin{aligned}
    \alpha_t &= \operatorname{sigmoid}(\operatorname{MLP}_c(c_t)),\\
    e_t^{\mathrm{goal}} &= \operatorname{MLP}_q(q_t^{\mathrm{goal}}),\\
    e_t &= (1-\alpha_t)\odot e_t^{\mathrm{base}}
           +\alpha_t\odot e_t^{\mathrm{goal}},
\end{aligned}
\label{eq:confidence-gated-goal}
\end{equation}
where $e_t^{\mathrm{base}}$ is the base embedding before goal fusion and $\odot$ denotes element-wise multiplication.
Adaptive layer normalization (AdaLN) injects this representation together with the denoising-time embedding into every block of both diffusion branches.
With this conditioning, the execution policy in Eq.~\ref{eq:problem-guided-execution} generates the guided action chunk:
\begin{equation}
    A_t^{\mathrm{guided}}\sim\pi_\theta
    (\cdot\mid g,I_t,\tau_t,q_t^{\mathrm{goal}},c_t).
    \label{eq:confidence-conditioned-execution}
\end{equation}

\paragraph{Learning confidence-conditioned guidance.}
We train the policy to interpret confidence by varying the precision of the target while keeping the demonstrated actions fixed.
For a demonstration tuple drawn from $\mathcal D_{\mathrm{demo}}$, the endpoint of the demonstrated chunk $A_t^\star$ provides the target:
\begin{equation}
\begin{aligned}
    q_t^\star&=\operatorname{EEF}(a_{t+H-1}^\star),\\
    \widehat q_t&=q_t^\star+\epsilon_t,\qquad
    \epsilon_t\sim P_{\sigma(c_t)}.
\end{aligned}
\label{eq:goal-corruption}
\end{equation}
The perturbation scale $\sigma(c_t)$ decreases as confidence increases.
Given $(g,I_t,\tau_t,\widehat q_t,c_t)$, the policy learns to reconstruct $A_t^\star$.
At high confidence, the target closely approximates the demonstrated endpoint.
At lower confidence, larger perturbations encourage the policy to rely on visual and tactile observations and learned manipulation skills to recover the demonstrated motion.

\subsection{Tactile Refinement of Guided Execution}
\label{sec:method-architecture}

To ground MLLM guidance in contact-sensitive actions, we extend RDT2~\cite{liu2026rdt2} with a Mixture-of-Transformers (MoT)~\cite{liang2024mixture} architecture that jointly generates actions and predicts future contact changes (Fig.~\ref{fig:method-overview}(b)).
For each of the four tactile sensors $j$, we define the image input and the force/torque prediction targets, respectively, as follows:
\begin{equation}
\begin{aligned}
    \Delta X_t^j &= X_t^j-X_0^j,\\
    d_{t,k}^j &= f_{t+k}^j-f_t^j,\quad k=1,\ldots,24.
\end{aligned}
    \label{eq:tactile-image-difference}
\end{equation}
Here, $X_t^j$ is the current tactile image in $\tau_t$, $X_0^j$ is the first image, and $f_t^j$ is the six-dimensional vector of forces and torques computed from $X_t^j$.

\paragraph{Action--Tactile MoT Architecture.}
The Action Expert generates an action chunk $A_t$, while the Tactile Expert predicts the corresponding sequence of contact changes $d_{t,k}^j$ across all four sensors.
Both experts share the denoising timestep $\lambda$ and the goal condition.
At each denoising step, bidirectional cross-attention lets the Action Expert attend to contact features and the Tactile Expert attend to motion features.
We supervise both predictions with paired actions and contact changes from the same demonstration.

\paragraph{Tactile image feature injection.}
To supply the Action Expert with current contact observations, we add a zero-initialized tactile cross-attention layer after VLM cross-attention and before the MLP.
A WAN VAE encoder~\cite{wan2025} processes the difference images $\Delta X_t^j$, and a CNN converts the resulting features into tactile tokens for this layer.
The Action Expert uses these tokens alongside features from the Tactile Expert to adjust motion and grip as contact evolves.

\begin{table*}[t]
\centering
\caption{Main results (\%, $\uparrow$). Subtasks are cumulative; Success Rate requires all three stages. Average Success Rate averages full-task success over five tasks. Average Weighted Score averages trial rewards of 0/0.3/0.6/1.0 for completing zero/one/two/three stages, on a 0--100 scale. Both averages require all five tasks. Best and second-best distinct results within each setting are bold and underlined; ties are marked equally. GPT-6 uses GPT-6-Astra with RoboProbe and is evaluated on five trials per task in each setting. The last two columns are ours: w/o MLLM is the tactile execution model alone, and \method is the full system.}
\label{tab:main-results}
\small
\setlength{\tabcolsep}{3pt}
\renewcommand{\arraystretch}{1.15}
\resizebox{\linewidth}{!}{%
\begin{tabular}{@{}ll|ccccccc|ccccccc@{}}
\hline
 & & \multicolumn{7}{c|}{\textbf{In Distribution (ID)}} & \multicolumn{7}{c}{\textbf{Out of Distribution (OOD)}} \\
\cline{3-16}
\textbf{Task} & \textbf{Subtask} & FTP1 & FoAR & \multicolumn{1}{c|}{RDP} & \multicolumn{1}{c|}{RDT2} & \multicolumn{1}{c|}{GPT-6} & w/o MLLM & \method & FTP1 & FoAR & \multicolumn{1}{c|}{RDP} & \multicolumn{1}{c|}{RDT2} & \multicolumn{1}{c|}{GPT-6} & w/o MLLM & \method \\
\hline
\multirow{3}{*}{\shortstack{Bottle\\Righting}} & 1: Reach bottle & \underline{0} & \textbf{100} & \textbf{100} & \textbf{100} & \textbf{100} & \textbf{100} & \textbf{100} & \underline{0} & \underline{0} & \underline{0} & \underline{0} & \textbf{100} & \underline{0} & \textbf{100} \\
 & 2: Stand bottle upright & 0 & \textbf{100} & 70 & 60 & 80 & \underline{90} & \textbf{100} & 0 & 0 & 0 & 0 & \textbf{100} & 0 & \underline{90} \\
 & \textbf{Success Rate} & 0 & \textbf{100} & 60 & 60 & 80 & \underline{90} & \textbf{100} & 0 & 0 & 0 & 0 & \underline{60} & 0 & \textbf{80} \\
\hline
\multirow{3}{*}{\shortstack{Cup\\Transfer}} & 1: Grasp cup & \textbf{100} & \underline{95} & 60 & 90 & 40 & \textbf{100} & \textbf{100} & 0 & 0 & 0 & 0 & \underline{40} & 0 & \textbf{100} \\
 & 2: Avoid water spills & \underline{90} & \underline{90} & 50 & 85 & 0 & \underline{90} & \textbf{100} & 0 & 0 & 0 & 0 & \underline{20} & 0 & \textbf{80} \\
 & \textbf{Success Rate} & \underline{90} & \underline{90} & 40 & 80 & 0 & \underline{90} & \textbf{100} & 0 & 0 & 0 & 0 & \underline{20} & 0 & \textbf{80} \\
\hline
\multirow{3}{*}{\shortstack{Chip\\Transfer}} & 1: Grasp chip & \underline{90} & \textbf{100} & 50 & 70 & 80 & 70 & 80 & \textbf{100} & \textbf{100} & 60 & 70 & \textbf{100} & \underline{80} & \textbf{100} \\
 & 2: Keep chip intact & \textbf{90} & \textbf{90} & 20 & 70 & 20 & 70 & \underline{80} & \textbf{100} & \textbf{100} & 0 & 70 & 40 & \underline{80} & 60 \\
 & \textbf{Success Rate} & 30 & \textbf{90} & 0 & 55 & 20 & 70 & \underline{80} & 0 & 0 & 0 & 0 & \underline{40} & 0 & \textbf{60} \\
\hline
\multirow{3}{*}{\shortstack{Tweezers\\Operation}} & 1: Grasp tweezers & 0 & 75 & 0 & \underline{90} & \textbf{100} & \textbf{100} & \textbf{100} & 0 & \underline{80} & 0 & 70 & \underline{80} & \underline{80} & \textbf{100} \\
 & 2: Pick up candy & 0 & \textbf{75} & 0 & 10 & 20 & 20 & \underline{60} & 0 & 0 & 0 & 0 & \textbf{40} & 0 & \underline{10} \\
 & \textbf{Success Rate} & 0 & \underline{50} & 0 & 0 & 20 & 20 & \textbf{60} & \underline{0} & \underline{0} & \underline{0} & \underline{0} & \textbf{20} & \underline{0} & \underline{0} \\
\hline
\multirow{3}{*}{\shortstack{Dropper\\Operation}} & 1: Grasp rubber bulb & \underline{0} & \textbf{100} & \textbf{100} & \textbf{100} & \textbf{100} & \textbf{100} & \textbf{100} & 0 & 40 & 10 & \underline{90} & 80 & \textbf{100} & \textbf{100} \\
 & 2: Draw liquid & 0 & 20 & 0 & 10 & \underline{40} & 10 & \textbf{70} & 0 & 0 & 0 & \underline{20} & \underline{20} & 0 & \textbf{80} \\
 & \textbf{Success Rate} & 0 & 5 & 0 & 0 & \underline{40} & 10 & \textbf{60} & 0 & 0 & 0 & 10 & \underline{20} & 0 & \textbf{70} \\
\hline
\multicolumn{2}{l|}{\textbf{Average Success Rate}} & 24 & \underline{67} & 20 & 39 & 32 & 56 & \textbf{80} & 0 & 0 & 0 & 2 & \underline{32} & 0 & \textbf{58} \\
\multicolumn{2}{l|}{\textbf{Average Weighted Score}} & 31.8 & \underline{77.5} & 35 & 56.7 & 47.6 & 67.4 & \textbf{85.4} & 12 & 19.2 & 4.2 & 20 & \underline{50} & 20.4 & \textbf{72.4} \\
\hline
\end{tabular}%
}
\end{table*}

\subsection{Training Recipe}
\label{sec:method-training}

\paragraph{Pretrained initialization.}
To build on existing manipulation priors, we initialize the action backbone from an RDT checkpoint pretrained on large-scale UMI data without tactile inputs.
We use the released pretrained weights; this initialization stage was performed by the original model developers.

\paragraph{Tactile-augmented continued pretraining.}
We continue training the extended model on over 1,800 hours of tactile-equipped UMI data collected by us (detailed in Appendix \ref{sec:implementation-datasets}).
This stage jointly trains tactile-conditioned action generation and the prediction of future changes in contact forces and torques.
We also train the goal interface using demonstration-derived targets with confidence-dependent perturbations as described in Eq.~\ref{eq:goal-corruption}.

\paragraph{Task-specific post-training.}
Finally, we use real-robot teleoperation demonstrations to adapt tactile-informed action generation to the target tasks.

Detailed training configurations and dataset descriptions are provided in Appendices~\ref{sec:implementation-training} and~\ref{sec:implementation-datasets}, respectively.

\section{Experiments}
\label{sec:exp}

\subsection{Experimental Setup}
\paragraph{Tasks and generalization settings.}
We evaluate whether \method can generalize beyond demonstrations while retaining fine-grained manipulation skills.
Our five real-world tasks cover fragile objects, liquids, and tools: Bottle Righting, Cup Transfer, Chip Transfer, Tweezers Operation, and Dropper Operation.
In-distribution (ID) trials follow the demonstration conditions.
Out-of-distribution (OOD) trials keep the task fixed while varying spatial arrangements, object properties, or visual context.
Appendix~\ref{sec:task-details} details the task setups, ID and OOD conditions, trial counts, and success criteria.

\paragraph{Baselines.}
We compare \method with three strong baselines for contact-rich manipulation.
FTP1~\cite{yuan2026ftp} learns transferable tactile skills from large-scale heterogeneous sensor data.
FoAR~\cite{he2025foar} integrates vision and force/torque feedback for reactive control, while RDP~\cite{xue2025reactive} combines slow trajectory generation with fast tactile feedback.
We also include RDT2~\cite{liu2026rdt2}, a generalist policy pretrained on large-scale UMI data.
To assess the benefit of coordination, we evaluate our tactile policy without MLLM guidance (w/o MLLM) and direct MLLM control using GPT-6-Astra with RoboProbe~\cite{zhang2026unexpected} (GPT-6).

\paragraph{Robot platform.}
We use two UR5e robot arms equipped with Zhixing parallel grippers and four Xense fingertip tactile sensors.
Appendix~\ref{sec:platform-details} describes the control interface.

\paragraph{Evaluation protocol and metrics.}
Each task comprises three cumulative stages.
We report success at the first two stages and full-task success after all three.
A weighted score gives partial credit for completed stages (Table~\ref{tab:main-results}).
We average each metric equally across tasks, separately for ID and OOD.
\subsection{Main Results}

\paragraph{Overall performance.} \method achieves 58\% average OOD success across five tasks (Table~\ref{tab:main-results}), compared with 32\% for direct GPT-6 control, 2\% for the strongest non-MLLM baseline (RDT2), and 0\% for our tactile policy alone. Coordination also raises the tactile policy's average OOD weighted score from 20.4 to 72.4. Under ID conditions, \method ranks first or jointly first on four of five tasks, averaging 80\% success versus 67\% for FoAR, 56\% for the tactile policy alone, and 32\% for GPT-6. These results demonstrate that coordinating MLLM guidance with learned tactile skills enables \method to generalize beyond demonstrations while maintaining strong in-distribution performance.

\begin{figure}[t]
    \centering
    \includegraphics[width=\linewidth]{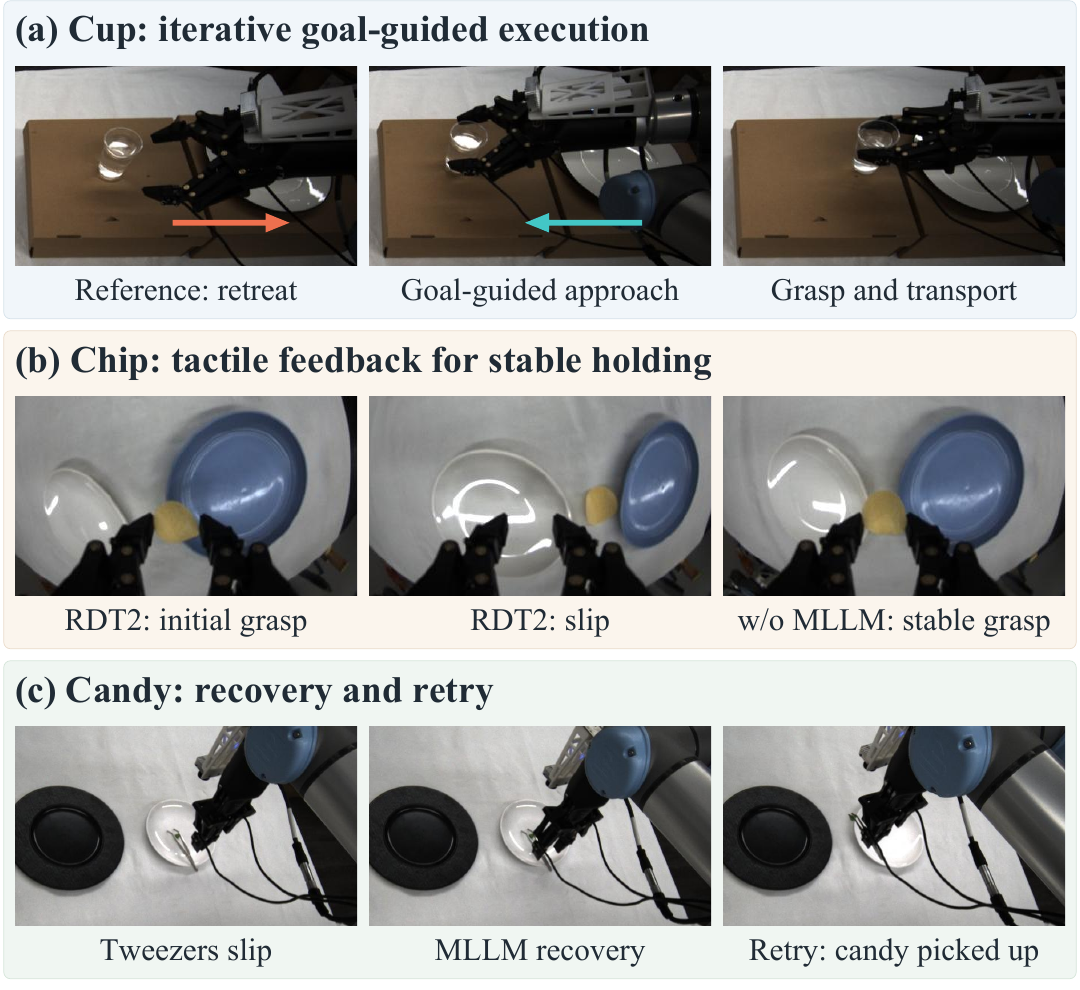}
    \caption{(a) Cup: successive MLLM goals redirect the unexecuted retreat reference toward successful grasp and transport; arrows are schematic. (b) Chip: RDT2 loses the chip during transfer (left, middle); tactile execution maintains its grasp in a comparison trial (right). (c) Candy: MLLM recovery enables successful pickup after tool slippage.}
    \label{fig:main-result-cases}
\end{figure}

\paragraph{MLLM guidance enables spatial generalization.} On OOD Cup Transfer, the unguided tactile policy fails to grasp the cup in every trial. With MLLM guidance, \method achieves 100\% grasp success and 80\% task success, compared with 40\% and 20\%, respectively, for direct GPT-6 control. As shown in Fig.~\ref{fig:main-result-cases}(a), the unguided policy proposes retreating from a suitable grasp position. Before this motion is executed, the MLLM redirects the policy toward the cup. Successive goals guide the transfer while allowing the policy to retain its learned grasping and transport skills.

\paragraph{Tactile execution improves contact reliability.} Our unguided tactile policy outperforms RDT2 on all five ID tasks, averaging 56\% success versus 39\%. On ID Chip Transfer, both policies grasp the chip intact in 70\% of trials, yet the tactile policy achieves 70\% task success compared with 55\% for RDT2. The narrow range of grasping forces between slippage and fracture makes maintaining a stable grasp particularly challenging. Without tactile feedback, RDT2 frequently loses contact during transfer, whereas our tactile policy continuously adjusts its grip in response to changing contact conditions (Fig.~\ref{fig:main-result-cases}(b)).

\paragraph{Learned manipulation skills improve precision over direct MLLM control.} On ID Tweezers, both GPT-6 and \method eventually grasp the tool in every trial, yet \method achieves 60\% success in both candy pickup and placement, compared with 20\% for direct GPT-6 control. Picking up the candy requires lowering the tweezer tips to the correct height while opening the gripper just enough to separate the tips without losing the tool. Under direct GPT-6 control, errors in height estimation led to missed pickups, and excessive gripper opening caused the tweezers to slip. \method's execution policy draws on human demonstrations to coordinate gripper opening with the approach motion as it follows the MLLM's spatial guidance.

\paragraph{Direct MLLM control enables recovery from unexpected events.} During manipulation, unexpected events can leave the robot in states rarely encountered in successful demonstrations, making autonomous recovery difficult for the learned policy. As illustrated in Fig.~\ref{fig:main-result-cases}(c), when the tweezers slip during candy pickup, the MLLM directly repositions the gripper, allowing the tactile policy to resume manipulation and successfully retry the pickup.

\begin{table}[t]
\centering
\caption{ID Tweezers (\%). Grasp, Pickup, and Success follow the cumulative stages in Table~\ref{tab:main-results}. Slip reports the percentage of trials with tool slippage, regardless of task success.}
\label{tab:abl-tweezers}
\footnotesize
\setlength{\tabcolsep}{3pt}
\begin{tabular*}{\linewidth}{@{\extracolsep{\fill}}lccc@{\hspace{10pt}}c@{}}
\toprule
Method & Grasp $\uparrow$ & Pickup $\uparrow$ & Success $\uparrow$ & Slip $\downarrow$ \\
\midrule
Direct MLLM & 100 & 20 & 20 & 80 \\
w/o MLLM & 100 & 20 & 20 & 20 \\
Propose-and-Select & 100 & 40 & 30 & 70 \\
Fixed confidence & 100 & 30 & 20 & 30 \\
w/o Direct Control & 100 & 40 & 40 & 40 \\
\method & 100 & 60 & 60 & 50 \\
\bottomrule
\end{tabular*}
\end{table}

\begin{table}[t]
\centering
\caption{ID Chip Transfer (\%). Frozen denotes a zero tactile image difference, equivalent to holding the tactile image at its initial frame. Other denotes remaining failures.}
\label{tab:abl-chip}
\footnotesize
\setlength{\tabcolsep}{3pt}
\begin{tabular*}{\linewidth}{@{\extracolsep{\fill}}llcccc@{}}
\toprule
MLLM & Touch & Success $\uparrow$ & Slip $\downarrow$ & Fracture $\downarrow$ & Other $\downarrow$ \\
\midrule
Off & Frozen & 40 & 30 & 30 & 0 \\
Off & Live & 70 & 20 & 0 & 10 \\
\midrule
On & Frozen & 40 & 20 & 40 & 0 \\
On & Live & 80 & 20 & 0 & 0 \\
\bottomrule
\end{tabular*}
\end{table}

\subsection{Ablation Studies}
\paragraph{Goal-conditioned coordination.}
On ID Tweezers, Propose-and-Select allows the MLLM to either accept the proposed motion or intervene directly. Compared with the standalone tactile policy, it improves candy pickup from 20\% to 40\% but increases tool slippage from 20\% to 70\% (Table~\ref{tab:abl-tweezers}). These results illustrate the trade-off between correcting spatial errors and preserving fine-grained manipulation skills under direct intervention. By incorporating MLLM guidance into learned action generation, \method allows the tactile policy to coordinate gripper opening with tool motion while following the intended spatial target. Compared with Propose-and-Select, \method increases candy pickup from 40\% to 60\%, reduces tool slippage from 70\% to 50\%, and doubles task success from 30\% to 60\%.

Adaptive confidence helps the policy align the tweezer tips with the candy. With confidence held fixed, we observed missed alignments, and pickup success fell from 60\% to 30\%. Disabling direct MLLM control for alignment, transport, and recovery reduced task success from 60\% to 40\%.

\paragraph{Online tactile feedback.}
On ID Chip Transfer, freezing tactile feedback reduces task success from 80\% to 40\% with MLLM guidance and from 70\% to 40\% without guidance (Table~\ref{tab:abl-chip}). With live feedback, we observed no fractures in either setting. With frozen feedback, chips fractured in 40\% of trials with guidance and 30\% without. These results suggest that live tactile feedback helps regulate grip force when handling fragile objects.

\section{Conclusion}
\label{sec:conclusion}
We presented \method, which combines goal-conditioned MLLM coordination with tactile refinement to extend learned manipulation skills beyond demonstrations.
Across five tasks, it achieves 58\% average OOD success versus 32\% for direct MLLM control and 2\% for the strongest non-MLLM baseline, while maintaining 80\% ID success.
These results support aligning spatial guidance with learned skills and physical contact for reliable fine-grained manipulation.

{
    \small
    \bibliographystyle{ieeenat_fullname}
    \bibliography{main}
}

\clearpage
\setcounter{page}{1}
\maketitlesupplementary
\appendix

\section{Robot Platform and Control Interface}
\label{sec:platform-details}
\subsection{Hardware and Observations} \label{sec:supp-hardware}
\begin{figure*}[t]
\centering
\includegraphics[width=\textwidth]{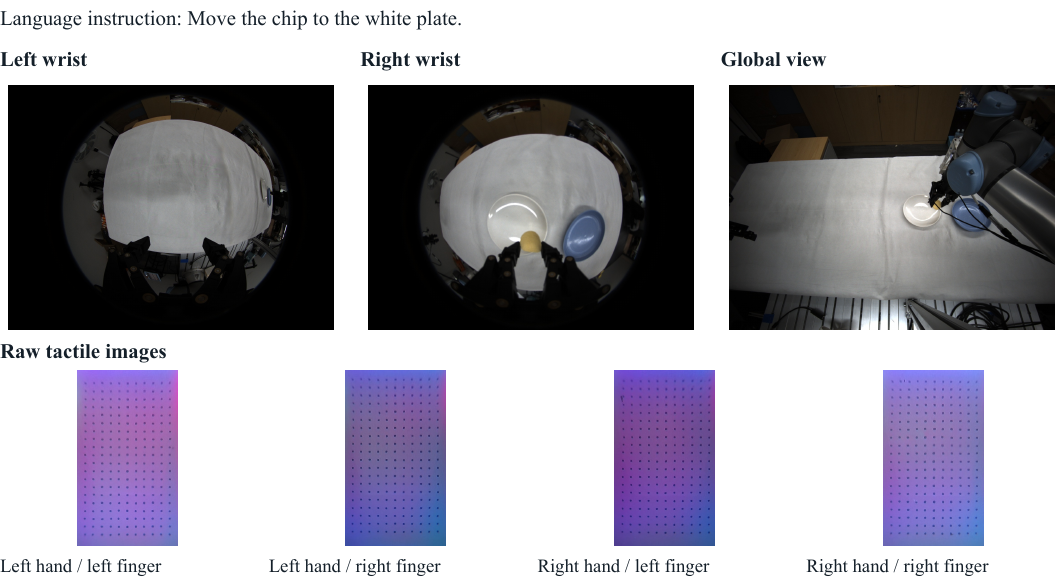}
\caption{Visual and tactile observations during Chip Transfer (ID).
The top row shows the left wrist, right wrist, and global views; the bottom row shows the four tactile images from the same observation update.
The execution model receives both wrist views and all four tactile streams.
}
\label{fig:supp-inputs}
\end{figure*}

The platform uses two six-joint UR5e arms, each equipped with a Zhixing parallel gripper.
Four Xense tactile sensors are mounted on the gripper fingers, with two sensors per gripper.
Two wrist-mounted RGB cameras and one fixed global RGB camera provide visual observations.
Each tactile sensor provides images of height 700 and width 400 pixels.
The MLLM receives wrist-camera and global RGB observations, whereas the execution model receives the two wrist views and tactile observations.
Figure~\ref{fig:supp-inputs} illustrates the available visual streams and the tactile inputs from a Chip Transfer trial.

\subsection{Action Representation and Coordinate Systems}
\label{sec:supp-action-interface}
Following RDT2\cite{liu2026rdt2}, the execution model predicts 24 future actions for times $t+1,\ldots,t+24$.
Each action contains 11 values per arm: TCP-relative translation (3), TCP-relative 6D rotation (6), normalized gripper opening (1), and grip-force control (1).
The 6D rotation stores the first two columns of the relative rotation matrix.
All 24 predicted poses use the current observed TCP pose as their common reference. \par The robot interface accepts absolute end-effector poses.
Before execution, the adapter converts each predicted relative transform $\Delta T_{t,k}^i$ to an absolute target in the robot's base frame:
\begin{equation}
T_{t+k}^i=T_t^i\Delta T_{t,k}^i,\qquad i\in\{R,L\},\quad k=1,\ldots,24,
\end{equation}
where $T_t^i$ is the current TCP pose of arm $i$ in that frame.
The resulting absolute pose is sent as a 3D position and a four-dimensional rotation representation, together with gripper opening and force control.
\subsection{Observation Updates and Execution}
\label{sec:supp-sensing}
The robot executes each complete 24-action chunk before the next inference cycle, which reads the latest frames from independently acquired camera and tactile streams.
Tactile reference images are collected at the beginning of each task and remain fixed throughout the trial. 
\section{Tasks and Evaluation Protocol}
\label{sec:task-details}
The five tasks require tactile feedback for stable contact, appropriate grip force, and precise object and tool manipulation.
Their OOD settings systematically evaluate scene, spatial, and object generalization through changes in backgrounds, distractors, object poses and layouts, container appearance, and object load.
\begin{figure*}[t]
\centering
\includegraphics[width=\textwidth]{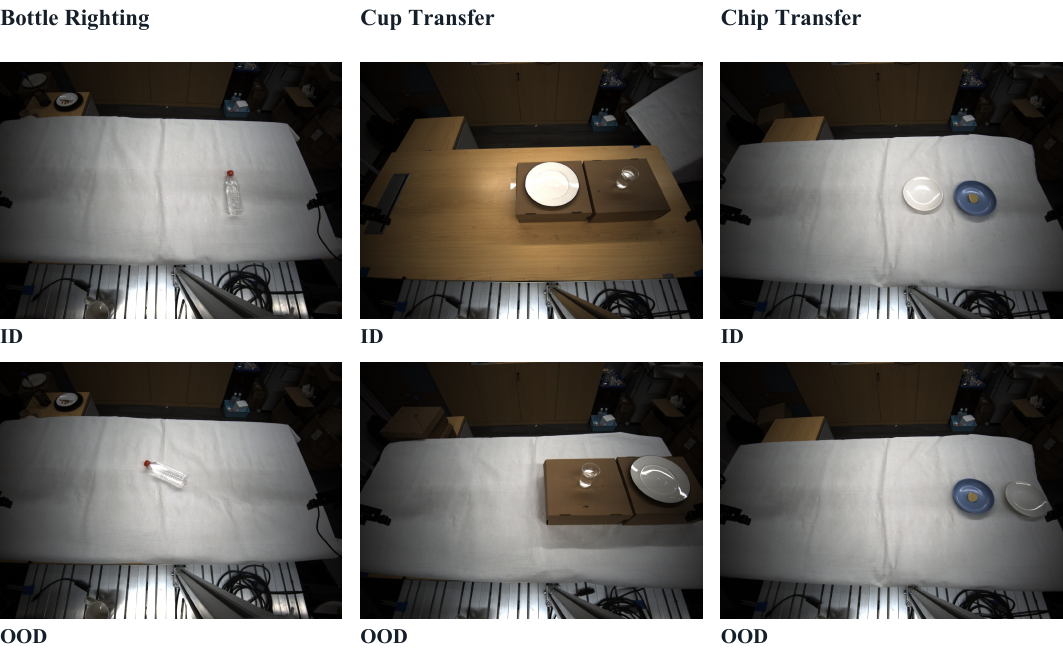}
\caption{Representative ID (top) and OOD (bottom) layouts for Bottle Righting, Cup Transfer, and Chip Transfer.
Each pair shows separate trials before manipulation; the descriptions below identify the visible scene changes.}
\label{fig:supp-layouts-objects}
\end{figure*}
\begin{figure*}[t]
\centering
\includegraphics[width=\textwidth]{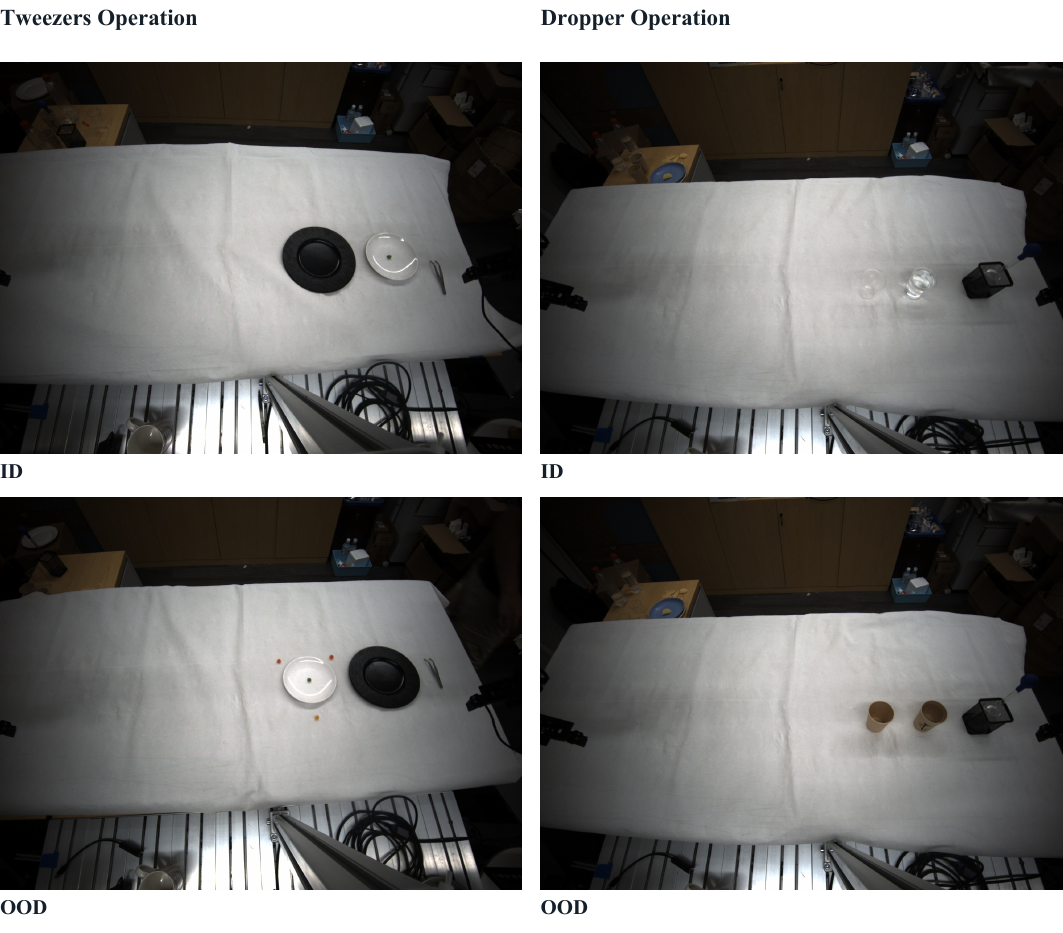}
\caption{Representative ID (top) and OOD (bottom) layouts for Tweezers Operation and Dropper Operation.
The views show the task objects before manipulation.
The OOD Tweezers scene includes a reversed plate arrangement and distractor candies of other colors; the Dropper scene uses opaque cups.}
\label{fig:supp-layouts-tools}
\end{figure*}

\label{sec:supp-task-definitions}
\label{sec:supp-scene-configurations}
\subsection{Bottle Righting}
\label{sec:supp-task-bottle}
The robot must right a water-filled bottle while keeping its base on the table.
Tactile feedback supports grip-force adjustment to prevent slipping while allowing the bottle to pivot on its base during righting.
\paragraph{Scene configurations.}
Figure~\ref{fig:supp-layouts-objects} contrasts representative ID and OOD layouts.
In the ID scene, the half-filled bottle lies toward the right of the table, approximately along the image's vertical axis.
In the OOD scene, the bottle is repositioned near the center, rotated diagonally, and approximately three-quarters filled with water, while the white table covering is retained.
The changed pose tests adaptation of the approach and righting motion, while the increased load tests contact-dependent grip adjustment to prevent slippage.
\paragraph{Evaluation criteria.}
\textbf{1: Reach bottle.} The gripper must establish a grasp with its fingers on opposite sides of the bottle.
\textbf{2: Stand bottle upright.} The bottle must remain upright after the gripper opens and releases it.
\textbf{Full-task success.} The robot must complete both stages while maintaining contact between the bottle base and the table throughout righting.
\subsection{Cup Transfer}
\label{sec:supp-task-cup}
The robot must transfer a transparent plastic cup filled with water onto a plate.
Excessive grip force deforms the flexible cup and can cause water to overflow.
Tactile feedback helps regulate grip force to maintain a stable grasp while avoiding deformation-induced spills.
\paragraph{Scene configurations.}
In the ID layout, the cup is to the right of the target plate on the uncovered table.
The OOD layout reverses their relative positions and adds a white table covering (Fig.~\ref{fig:supp-layouts-objects}).
The changed background and arrangement test whether the robot can adapt its approach and transfer motion while maintaining stable contact with the cup.
\paragraph{Evaluation criteria.}
\textbf{1: Grasp cup.} The gripper must securely hold the cup between fingers placed on opposite sides of its body.
\textbf{2: Avoid water spills.} The robot must transport the grasped cup without spilling water.
\textbf{Full-task success.} The robot must complete both stages and leave the cup stably on the target plate after the gripper withdraws.
Any water overflow or spillage visible to the naked eye counts as spilling.
\subsection{Chip Transfer}
\label{sec:supp-task-chips}
The robot must transfer a chip from a blue plate to a white plate without breaking it.
Tactile feedback supports a grip strong enough to retain the chip during transfer while limiting contact force to preserve the fragile object.
\paragraph{Scene configurations.}
The white target plate is to the left of the blue source plate in the ID layout.
In the OOD layout, the white target plate is moved to the right, near the table edge (Fig.~\ref{fig:supp-layouts-objects}).
The transfer direction remains blue plate to white plate.
The relocated target tests whether the robot redirects transport toward the current destination while preserving its delicate grasp.
\paragraph{Evaluation criteria.}
\textbf{1: Grasp chip.} The gripper must hold the chip between opposing fingers.
\textbf{2: Keep chip intact.} The grasped chip must remain unbroken during handling.
\textbf{Full-task success.} The robot must complete both stages and release the intact chip onto the white target plate.
\subsection{Tweezers Operation}
\label{sec:supp-task-tweezers}
The robot must use tweezers to transfer a gummy candy from a white plate to a black plate.
Tactile feedback supports control of pressure on the tweezers to grasp and release the candy while retaining the tool.
\paragraph{Scene configurations.}
The ID layout places the black target plate to the left of the white source plate.
The OOD layout reverses the plate order and adds small candies of other colors near the source plate (Fig.~\ref{fig:supp-layouts-tools}).
These distractors test whether the robot can identify and pick up the target candy amid visual interference, while the reversed layout requires adapting the transfer direction.
The tweezers are initially placed on the table to the right of the plates.
\paragraph{Evaluation criteria.}
\textbf{1: Grasp tweezers.} The gripper must hold the tweezers in a configuration suitable for squeezing their arms and using their tips.
Knocking the tweezers over and grasping them sideways, or holding them by the tips used to grasp the candy, does not satisfy this criterion.
\textbf{2: Pick up candy.} The robot must grasp and lift the target candy with the tweezer tips.
\textbf{Full-task success.} The robot must complete both stages and release the candy onto the black target plate while retaining the tweezers.
\subsection{Dropper Operation}
\label{sec:supp-task-dropper}
The robot must use a dropper to draw liquid from one cup and dispense it into another.
Tactile feedback supports controlled compression and release of the rubber bulb for liquid transfer while maintaining the grasp.
\paragraph{Scene configurations.}
The ID layout uses transparent source and target cups.
The OOD layout replaces them with opaque paper cups while retaining the left--right arrangement and the dropper stand on the right (Fig.~\ref{fig:supp-layouts-tools}).
The changed cup appearance tests whether the robot can localize the source and target openings and perform liquid transfer with unfamiliar containers.
\paragraph{Evaluation criteria.}
\textbf{1: Grasp rubber bulb.} The gripper must hold the dropper by its rubber bulb in a position that permits compression; grasping the glass tube does not count.
\textbf{2: Draw liquid.} The robot must draw more than 1\,ml of liquid into the dropper.
\textbf{Full-task success.} The robot must complete both stages and dispense the liquid into the target cup, leaving less than 0.5\,ml in the dropper without spilling liquid outside the target cup.
Any liquid overflow or spillage visible to the naked eye counts as spilling.
\subsection{Shared Evaluation Rules and Metrics}
\label{sec:supp-evaluation-rules}
Stage success is cumulative: a later stage counts only if all preceding stages have been completed.
Completing all three stages constitutes full-task success.
A trial receives a score of 0, 0.3, 0.6, or 1.0 for completing zero, one, two, or three stages, respectively.
Success rates and weighted scores are averaged over trials within each task; the overall averages give equal weight to the five tasks and are computed separately for ID and OOD settings.
Each reported rate uses all recorded trials for that method, task, and setting.
For each task in each of the ID and OOD settings, we evaluate GPT-6 on five trials, FoAR and RDT2 on 20 trials each, and all other methods on 10 trials each.
Human intervention is prohibited during a trial.
\section{Implementation Details}
\label{sec:implementation-details}

\subsection{Model Architecture}
\label{sec:implementation-architecture}
\paragraph{Visual and tactile preprocessing.}
The execution model processes the two wrist views together with four tactile streams.
Each wrist image is resized to $384\times384$ pixels, and the left and right views are concatenated horizontally before entering the vision-language processor.
The four tactile streams are processed separately by the shared tactile encoder, whose features provide contact information directly to the execution backbone.
Each tactile image and its reference are resized to $352\times208$ pixels (height $\times$ width).
The tactile encoder receives normalized difference images computed between the current tactile images and their fixed references.
During training, the reference is the first image of the episode and remains fixed across sampled windows.
\paragraph{Expert architecture.}
Table~\ref{tab:supp-architecture} summarizes the execution model.
The action expert predicts 24 future actions, each containing 22 values across both arms, using the representation described in Appendix~\ref{sec:supp-action-interface}.
A shared CNN compresses the Wan2.2 VAE features into four tokens per tactile sensor.
Three $3\times3$ convolutions use channel widths $48\rightarrow256\rightarrow256\rightarrow1024$, strides $(1,2,2)$, and SiLU activations, followed by $2\times2$ adaptive pooling.
Sensor and spatial embeddings identify the resulting 16 tokens.
\begin{table}[t]
\centering
\small
\caption{Execution-model architecture.
Layer indices are zero-based.}
\label{tab:supp-architecture}
\begin{tabular}{@{}p{0.51\linewidth}p{0.43\linewidth}@{}}
\toprule
Parameter & Configuration \\
\midrule
Vision-language encoder & RDT2-VQ \\
Tactile image encoder & Wan2.2 VAE \\
Action / tactile expert depth & 14 / 6 \\
Hidden dimension & 1,024 \\
Self-attention query / KV heads & 8 / 4 \\
Future tokens per expert & 24 \\
Register tokens per expert & 4 \\
Current tactile tokens & $4\times4=16$ \\
Action / contact output per step & 22 / 24 \\
Coupled action layers & 2, 4, 6, 8 \\
Corresponding tactile layers & 0, 1, 2, 3 \\
Confidence gate MLP widths & $4\rightarrow32\rightarrow1024$ \\
Inference solver / steps & Euler / 5 \\
\bottomrule
\end{tabular}
\end{table}
Within each action block, self-attention is followed by cross-attention to the vision-language features, then tactile attention, and finally the feed-forward network.
At the coupled layers, the action tokens and tactile-future tokens exchange information through joint attention: both groups query keys and values from the action tokens, tactile-future tokens, and current tactile observation tokens.
The current tactile observation tokens serve as a fixed context and are not updated by this interaction.
We place cross-expert coupling in the earlier layers to coordinate the emerging action and contact predictions, leaving later layers to refine their respective outputs.
The remaining action layers continue to attend to the current tactile observations, while the final two tactile layers refine the contact prediction.
Output projections of the added cross-attention paths are initialized to zero.
\paragraph{Confidence-conditioned goals.}
The model encodes the two current gripper openings together with a 10-dimensional end-effector goal for each arm: relative position (3), relative rotation (6), and absolute opening (1).
These form a 22-dimensional state input.
An explicit goal-presence indicator distinguishes unguided reference prediction from goal-conditioned generation.
The interface represents goal confidence $c_t$ in Eq.~\ref{eq:confidence-gated-goal} through four \texttt{noise\_scale} values in $[0,1]$, one for pose and one for gripper opening per arm. Lower values indicate higher confidence. The gate receives these scales directly, using the same convention as the training perturbations in Table~\ref{tab:supp-goal-noise}. In the fixed-confidence ablation (Table~\ref{tab:abl-tweezers}), we set all four scales to $0.6$ for every guided prediction.
A two-layer MLP with a SiLU activation and sigmoid output produces a channel-wise gate between the goal-conditioned state embedding and an embedding retaining only the current gripper openings.
When the goal is absent, the latter embedding is used directly.
The resulting 1,024-dimensional embedding is concatenated with the flow-time embedding and supplied through AdaLN to both experts.
\paragraph{Contact prediction targets.}
The tactile expert predicts changes in the six force/torque components of each sensor relative to the current frame.
For sensor $j$ and future step $k$, its target is
\begin{equation}
d_{t,k}^j=f_{t+k}^j-f_t^j,\qquad k=1,\ldots,24,
\end{equation}
where $f_t^j=(F_x,F_y,F_z,T_x,T_y,T_z)_t^j$ contains the three force and three torque components computed from sensor $j$'s raw tactile image using a rule-based algorithm.
The prediction target is the change in these components relative to the current observation.
Four sensors produce a $24\times24$ target sequence: 24 future steps, each with 24 force/torque values.
Action and contact targets are normalized separately, and invalid target components are masked in the loss.

\subsection{Training Configuration}
\label{sec:implementation-training}
All five tasks use the same tactile-augmented pretrained model, followed by task-specific post-training with cosine learning-rate decay.
Table~\ref{tab:supp-training} lists the training settings.
The vision-language encoder and Wan VAE are frozen; the execution backbone, tactile expert, tactile adapters, and goal-conditioning modules are optimized.
\begin{table}[t]
\centering
\small
\caption{Training configuration.
Tactile-augmented continued pretraining produces a shared execution model, which is then adapted to each task through post-training.}
\label{tab:supp-training}
\begin{tabular}{@{}p{0.55\linewidth}p{0.39\linewidth}@{}}
\toprule
Parameter & Value \\
\midrule
\multicolumn{2}{@{}l}{\textit{Tactile-augmented continued pretraining}} \\
Optimizer & AdamW \\
Learning rate & $10^{-4}$ \\
Learning-rate schedule & Constant \\
Warmup & None \\
Global batch size & 512 \\
Optimization steps & 71,936 \\
Mixed precision & bfloat16 \\
\midrule
\multicolumn{2}{@{}l}{\textit{Task-specific post-training}} \\
Optimizer & AdamW \\
Initial learning rate & $10^{-4}$ \\
Learning-rate schedule & Cosine decay \\
Warmup steps & 0 \\
Global batch size & 512 \\
Adam $\beta_1,\beta_2$ & $(0.9,0.999)$ \\
Weight decay & 0.01 \\
Adam $\epsilon$ & $10^{-8}$ \\
Gradient norm clipping & 1.0 \\
Mixed precision & bfloat16 \\
\midrule
\multicolumn{2}{@{}l}{\textit{Shared conditioning and objective}} \\
Whole-goal dropout & 0.15 \\
Contact-loss weight & 0.5 \\
Flow-time distribution & Logistic-normal \\
\bottomrule
\end{tabular}
\end{table}
Task-specific post-training uses 2,000 optimization steps for Bottle, Cup, and Chips, and 5,000 steps for Tweezers and Dropper.
\paragraph{Goal perturbations.}
Training goals are extracted from the end-effector pose and gripper opening of the final demonstrated action at $t+24$ in each 24-step prediction window, then perturbed before normalization.
For each arm, independent pose and gripper noise scales are sampled uniformly from $[0,1]$.
The pose scale controls Gaussian noise in translation and rotation-vector coordinates; the gripper scale controls noise in normalized opening.
Table~\ref{tab:supp-goal-noise} gives the component-wise standard deviations.
Perturbed openings are clipped to $[0,1]$.
With probability 0.15, the entire two-arm goal is dropped while retaining the current gripper openings.
These samples also train the unguided reference-prediction mode.
\begin{table}[t]
\centering
\small
\caption{Goal perturbations.
Each arm samples independent $s_p,s_g\sim\mathcal{U}(0,1)$; larger scales represent lower confidence.}
\label{tab:supp-goal-noise}
\begin{tabular}{@{}ll@{}}
\toprule
Goal component & Gaussian standard deviation \\
\midrule
Translation, per axis & $0.03s_p$ m \\
Rotation vector, per axis & $10s_p$ degrees \\
Normalized gripper opening & $0.30s_g$ \\
\bottomrule
\end{tabular}
\end{table}
\paragraph{Joint flow-matching objective.}
The action and tactile experts share a flow time $r\in(0,1)$ sampled from a logistic-normal distribution with parameters $(0,1)$.
For either normalized target $x\in\{A,D\}$, the noisy input is $x_r=rx+(1-r)\epsilon_x$, with independent Gaussian noise $\epsilon_x\sim\mathcal{N}(0,\mathbf{I})$ for the two branches.
Each expert predicts the velocity $x-\epsilon_x$.
The training objective is
\begin{equation}
\mathcal{L}=\mathcal{L}_{\mathrm{action}}+\lambda\mathcal{L}_{\mathrm{contact}},
\end{equation}
where $\lambda=0.5$ and each term is the mean squared velocity error over its valid target components.
Inference starts both branches from Gaussian noise and uses five Euler updates with the same flow-time progression.
The generated action sequence is sent to the execution interface.

\subsection{Datasets}
\label{sec:implementation-datasets}
Training starts from a released RDT checkpoint pretrained on UMI demonstrations.
For tactile-augmented continued pretraining, we use approximately 1,800 hours of demonstrations collected by our team with tactile-equipped handheld UMI grippers.
The recordings pair two wrist-camera views and four tactile image streams with bilateral motion and gripper measurements, providing visual, tactile, and action data for learning contact-sensitive manipulation.
We subsequently adapt the execution model to the five evaluated tasks using task-specific real-robot teleoperation demonstrations.

\subsection{MLLM Interface and Inference Procedure}
\label{sec:supp-mllm-interface}
\paragraph{Observations and execution interfaces.}
Both agents receive the task instruction, wrist-camera and global RGB observations, measured TCP poses and gripper openings, and tool feedback.
The direct MLLM baseline generates robot targets through \texttt{move\_eef}.
In \method, the same observations are supplemented with a subsampled, unexecuted reference trajectory from the tactile execution model.
The MLLM can accept that reference through \texttt{accept\_rdt}, request new goal-conditioned inference through \texttt{move\_eef\_rdt}, or use direct control for recovery.
Accepting a reference executes the cached full action chunk; goal-conditioned execution uses the same model weights to generate a new chunk.
Tactile observations are supplied to the execution model.

The complete deployment prompts are provided in Appendix~\ref{sec:supp-prompts}.

\paragraph{Runtime settings.}
Both the direct MLLM baseline and \method use \texttt{gpt-6-astra} with reasoning effort set to \texttt{xhigh}.
The context retains the two most recent interaction rounds.
For \method, each 24-step reference trajectory is subsampled to four points before being presented to the MLLM.

\section{Baseline Configurations}
\label{sec:supp-baselines}
For each task, all learned methods use the same task-specific demonstration data and data-cleaning rules.
Their pretrained initializations and model-specific training configurations are described below.

\paragraph{FTP1.}
We adapt the pretrained FTP1 policy to our robot using task-specific demonstrations.
Its inputs include both wrist-camera views, four raw Xense tactile image streams, and proprioceptive state.
The Xense tactile encoder is initialized from the pretrained GelSightMini encoder, and the policy predicts 24-step action chunks with relative end-effector motions and gripper opening and force commands.
Fine-tuning uses AdamW for 20,000 steps with batch size 64, 500 warmup steps, and a learning rate that decays from $5\times10^{-5}$ to $5\times10^{-6}$.

\paragraph{FoAR.}
We adapt FoAR to right-wrist RGB observations and fingertip force/torque sensing on our platform.
The force input contains 24 observations of the three-axis force and torque from each of the two right-hand tactile sensors.
The model predicts 24-step action chunks comprising relative TCP translation, 6D rotation, gripper opening, and gripper force commands, and replans after each chunk.
Measured TCP position is not supplied as a network condition.
Deployment retains learned contact gating with a classification threshold of 0.9 and disables the additional reactive gripper-force rule.
Gripper opening is binary for Bottle, Cup, and Chip, and continuous for Tweezers and Dropper.
Task-specific policies share the architecture and main training settings: batch size 240, 200 epochs, a configured learning rate of $3\times10^{-4}$, color jitter, and random affine augmentation.

\paragraph{RDP.}
We initialize RDP from the authors' released action-autoencoder and latent-diffusion-policy checkpoints and adapt both components to our demonstrations.
The policy receives two wrist-camera views, proprioceptive state, and 24 force/torque channels from the four tactile sensors.
It uses two visual observation steps and a 32-step prediction horizon, with action outputs extended to include gripper force commands.
The action autoencoder is trained for 60 epochs with batch size 64 and learning rate $10^{-3}$.
The latent diffusion policy is trained for 10 epochs with batch size 8 and learning rate $10^{-4}$, using $10^{-5}$ for its visual backbone.
Both stages use AdamW, with 100 and 500 warmup steps, respectively.
Deployment uses eight DDIM steps, with nominal inference and control rates of 7.5 and 30\,Hz.

\paragraph{RDT2 and the tactile execution model.}
The RDT2 baseline is initialized directly from the released RDT2-FM checkpoint, with one additional gripper-force output per arm.
It retains the original state adaptor with a zero-valued 20-dimensional state input and receives no tactile observations or MLLM goals.
Each task-specific policy is trained for 5,000 steps with a constant learning rate of $10^{-4}$ and a global batch size of 512.
The w/o MLLM variant uses our tactile-augmented execution model independently, without MLLM-generated goals or direct MLLM actions.
Its architecture and training are described in Appendix~\ref{sec:implementation-architecture} and Appendix~\ref{sec:implementation-training}.

\paragraph{Direct MLLM control.}
The direct MLLM baseline generates end-effector, gripper-opening, and gripper-force commands through the direct-control interface.
Its observation interface and context settings are described in Appendix~\ref{sec:supp-mllm-interface}; the complete prompt appears in Appendix~\ref{sec:supp-prompts}.

\begin{figure*}[t]
\centering
\includegraphics[width=0.86\textwidth]{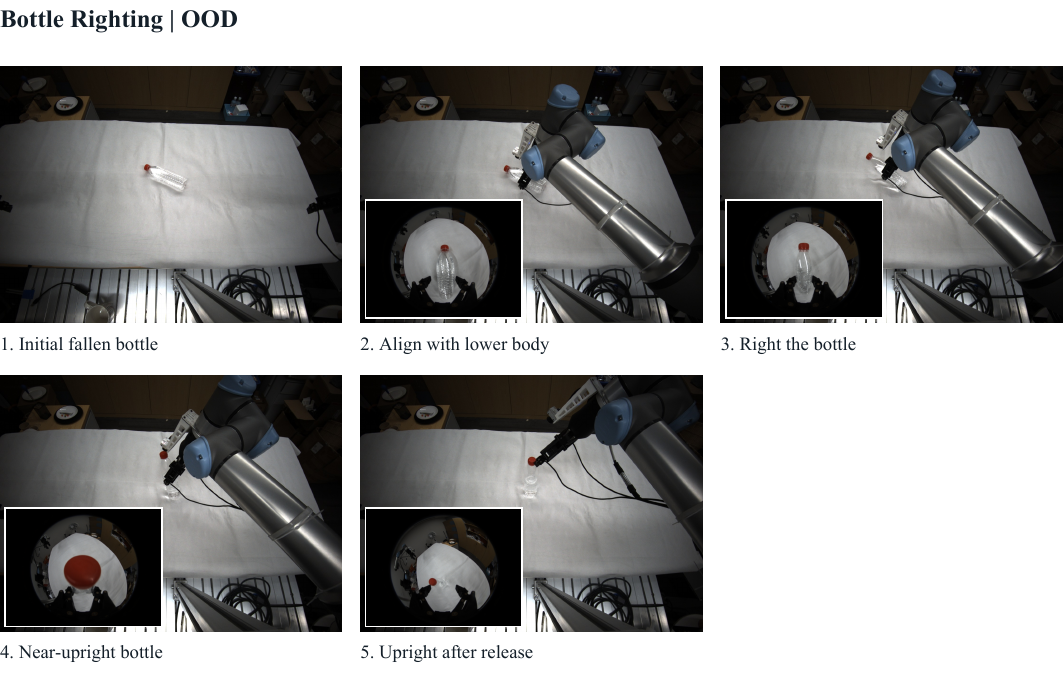}
\caption{Bottle Righting (OOD): approach the lower body, progressively right the bottle, and release it upright.}
\label{fig:supp-bottle-sequence}
\end{figure*}

\section{Additional Experimental Results}
\label{sec:more-experimental-results}
\subsection{Complete Task Execution Sequences}
\label{sec:supp-task-sequences}
\begin{figure*}[p]
\centering
\includegraphics[width=0.86\textwidth]{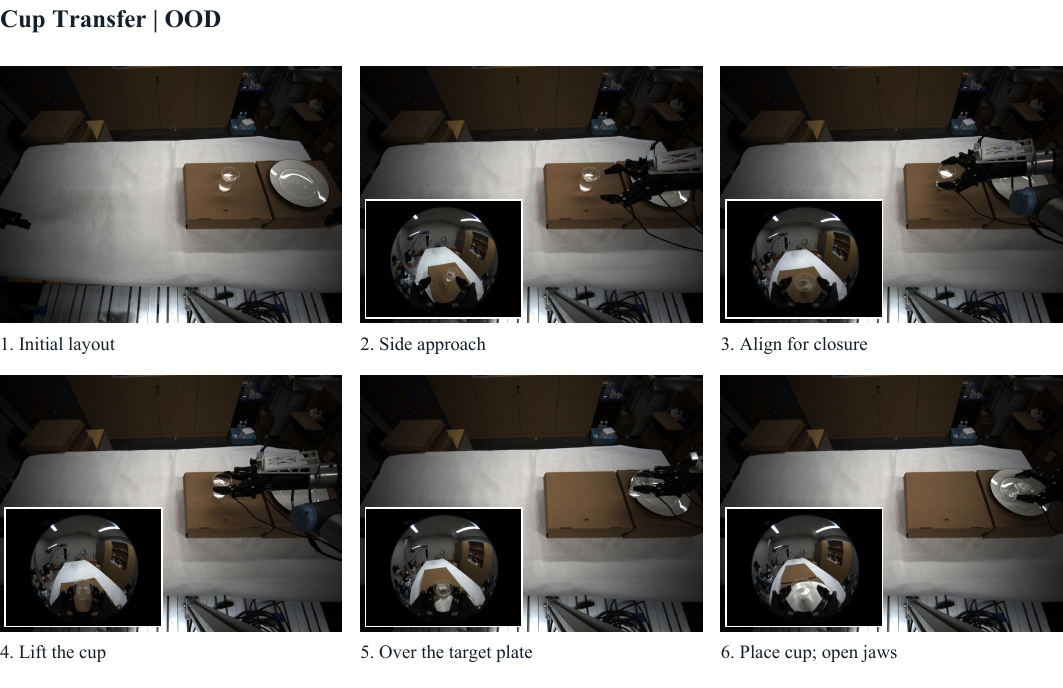}
\caption{Cup Transfer (OOD): establish a side grasp, lift and transport the cup, and place it on the target plate with the jaws open.}
\label{fig:supp-cup-sequence}
\end{figure*}

\begin{figure*}[p]
\centering
\includegraphics[width=0.86\textwidth]{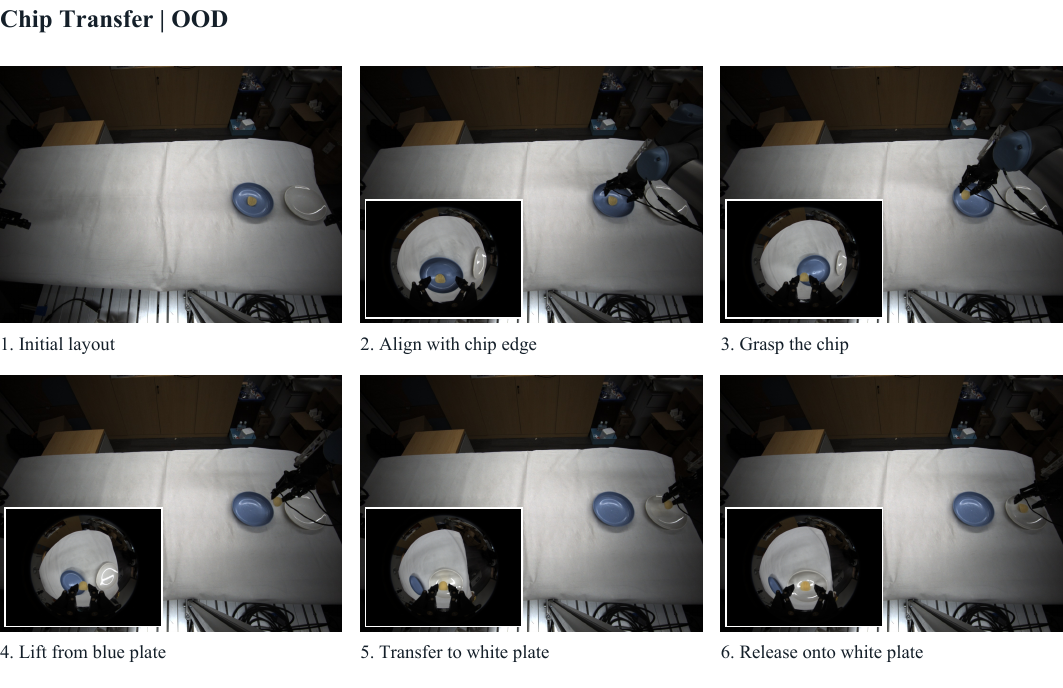}
\caption{Chip Transfer (OOD): align with the chip edge, grasp and lift the chip from the blue plate, and release it onto the white plate.}
\label{fig:supp-chip-sequence}
\end{figure*}

\begin{figure*}[p]
\centering
\includegraphics[width=0.86\textwidth]{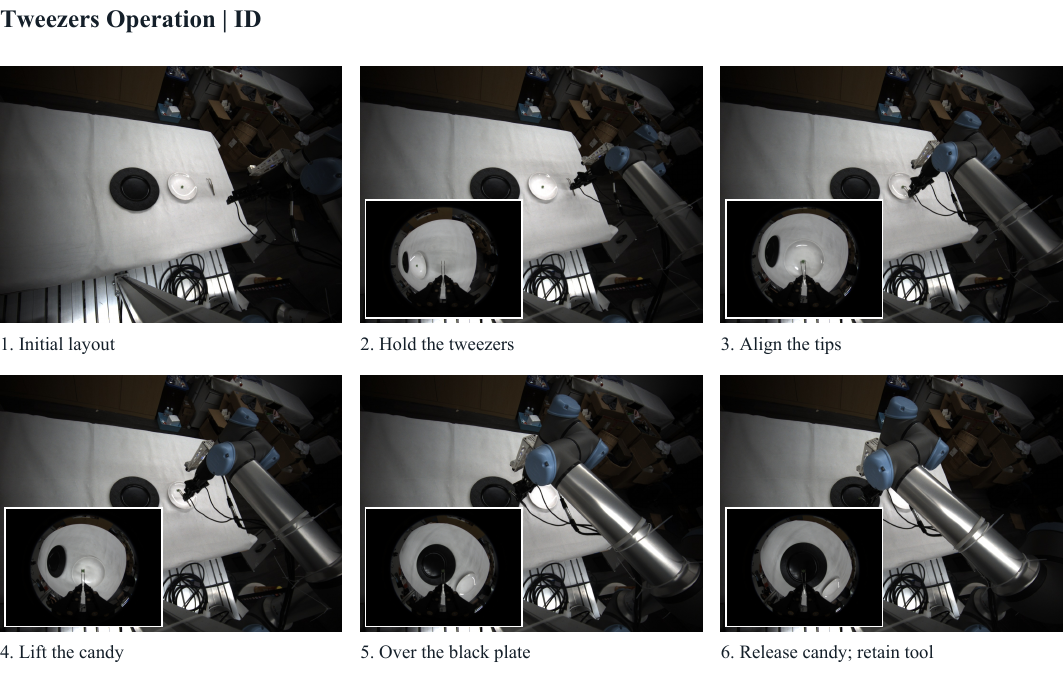}
\caption{Tweezers Operation (ID): acquire the tool, align its tips with the candy, and transfer and release the candy while retaining the tweezers.}
\label{fig:supp-tweezers-sequence}
\end{figure*}

\begin{figure*}[p]
\centering
\includegraphics[width=0.86\textwidth]{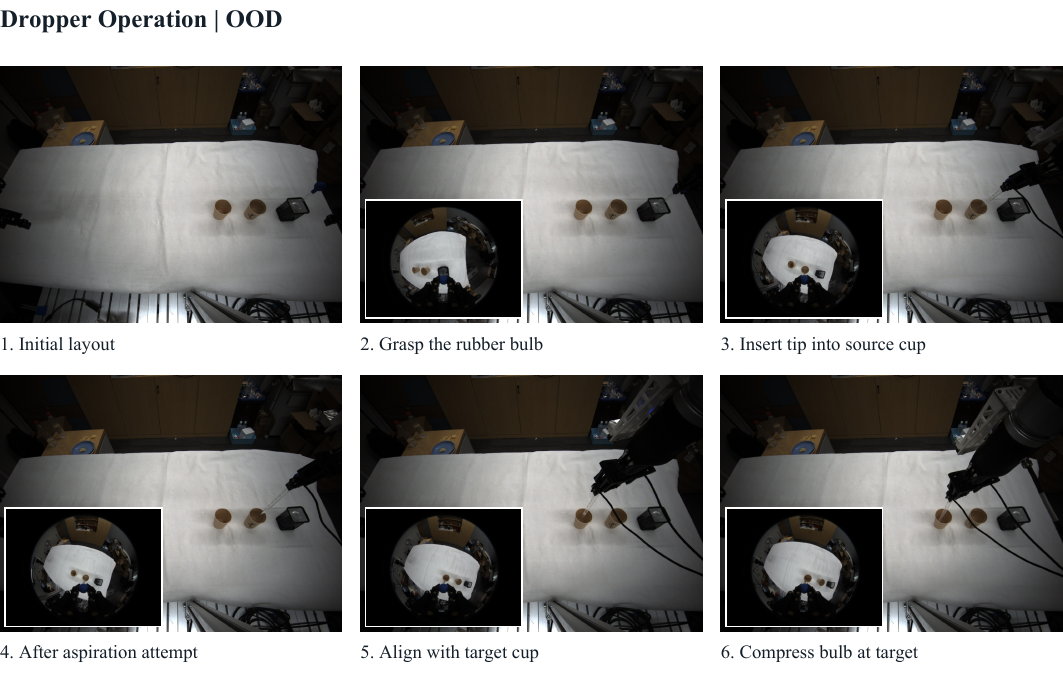}
\caption{Dropper Operation (OOD): grasp the rubber bulb, insert the tip into the source cup, and move to the target cup for dispensing.
The opaque cups obscure the liquid; the frames show the manipulation stages rather than a measurement of transferred volume.}
\label{fig:supp-dropper-sequence}
\end{figure*}

Figures~\ref{fig:supp-bottle-sequence}--\ref{fig:supp-dropper-sequence} show complete task progression through selected key frames from individual trials.
Bottle, Cup, Chip, and Dropper are shown in OOD settings, while Tweezers is shown in an ID setting.
Panels are ordered chronologically from left to right and then top to bottom; insets show the right-wrist view from the same observation update.

\subsection{Iterative Goal-Guided Execution}
\label{sec:supp-goal-sequence}
\begin{figure*}[p]
\centering
\includegraphics[width=\textwidth]{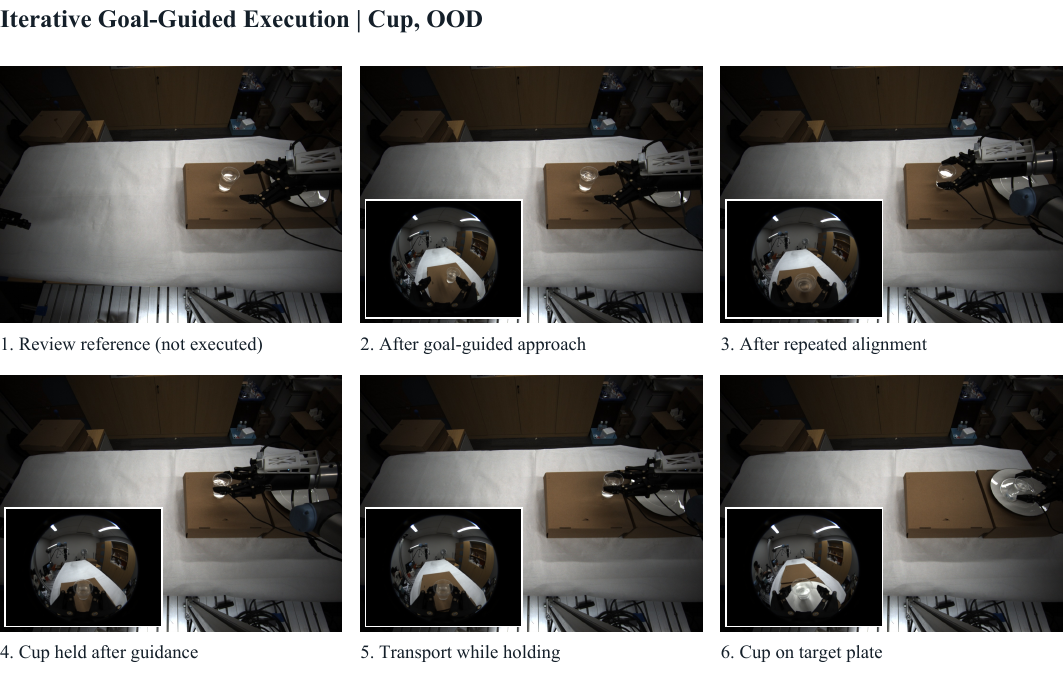}
\caption{Iterative coordination in Cup Transfer (OOD).
The reference reviewed in panel 1 is not executed; panel 2 follows the first illustrated goal-guided approach.
Panels 3--6 show later alignment, holding, transport, and placement from the same trial.
The grasp results from multiple coordination rounds.}
\label{fig:supp-cup-guidance}
\end{figure*}

The Cup sequence in Fig.~\ref{fig:supp-cup-guidance} shows how repeated goal guidance changes an initially unsuitable approach before a stable grasp is established.
At the first illustrated observation, the unguided reference predicts a 66.9\,mm retreat along the positive $Y$ direction and is not executed.
The MLLM supplies an approach goal with an open gripper and a side-grasp orientation.
A fresh goal-conditioned prediction instead ends 14.5\,mm along negative $Y$ relative to its starting position, directing the approach toward the cup.
Subsequent goal-conditioned executions, interleaved with direct alignment, establish the grasp before transport and placement.

\subsection{Tactile-Informed Contact and Holding}
\label{sec:supp-contact-sequence}
The wrist views in Fig.~\ref{fig:supp-chip-sequence} show the chip retained through lifting and transfer before release onto the target plate.
Figure~\ref{fig:supp-inputs} provides a separate ID example of the visual and tactile observations available while holding a chip.
Together, the views document the contact-sensitive execution stages and the sensory inputs used by the execution model.

\subsection{Recovery and Retry}
\label{sec:supp-recovery-sequence}
\begin{figure*}[p]
\centering
\includegraphics[width=\textwidth]{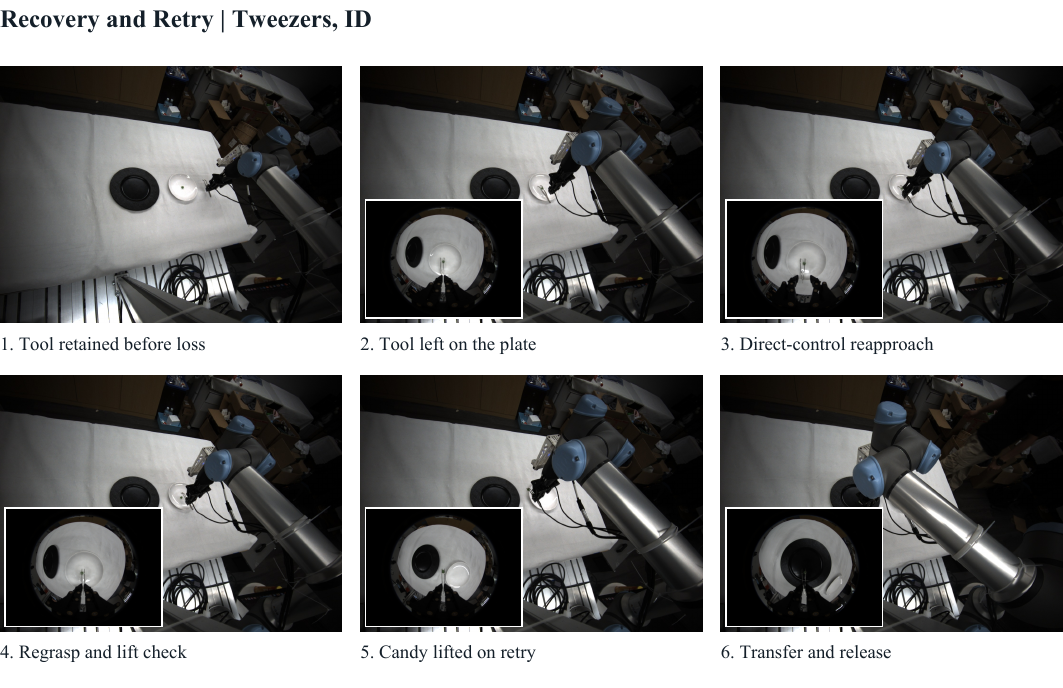}
\caption{Recovery and retry in Tweezers Operation (ID).
After the tweezers are left on the plate, direct repositioning and renewed learned execution restore tool use, enabling candy pickup and transfer.
All six panels belong to the same trial; the selected frames bracket the loss rather than showing its exact instant.}
\label{fig:supp-tweezers-recovery}
\end{figure*}

Figure~\ref{fig:supp-tweezers-recovery} follows one ID trial from loss of the tweezers to a successful retry.
The tool is initially retained, but later remains on the plate with the gripper empty.
Direct MLLM control repositions the gripper for a new approach, followed by learned execution to reacquire the tweezers.
The robot then lifts the candy and resumes transfer and release.

\clearpage
\onecolumn
\section{MLLM Prompts}
\label{sec:supp-prompts}
The following blocks reproduce the prompt text for the evaluated configuration, with shared context shown once.
Task objectives are supplied separately as task instructions.

\subsection{Shared Context}
\label{sec:supp-shared-prompt}
\begin{paperprompt}{Shared Context | Coordinates, cameras, and feedback}
Motion tools use absolute configured UR5e TCP targets in each arm's
calibrated policy frame. TCP (Tool Center Point) is the configured tool
reference point whose position and orientation are measured and commanded.
Its tool offset is already applied; do not add another offset. Positions
are in metres. There is no depth or world-coordinate query.

Orientation fields are absolute target angles in degrees from the fixed
straight-down reference, not increments from the current orientation.
At pitch_deg=roll_deg=yaw_deg=0, TCP +Z points down and TCP +X points along
policy +X (reference Rx(180 degrees)). The interface names are:
pitch_deg about fixed policy +X, roll_deg about fixed policy +Y, and yaw_deg
about fixed policy +Z. Use the right-hand rule for positive angles; apply
these extrinsic rotations in X, then Y, then Z order to the reference.
With the other angles zero, pitch_deg=+90 points TCP +Z toward policy +Y;
roll_deg=+90 points TCP +Z toward policy -X. With pitch_deg=roll_deg=0,
yaw_deg changes the gripper heading while keeping TCP +Z pointing down.
For example, to add 10 degrees to a measured yaw_deg=30, command yaw_deg=40.

Gripper values are in [0,1]: 0 closed and 1 open. Arm and gripper motion may
occur together. Use separate
calls when opening or closing must wait until approach is complete.

If done is available, call it once the images confirm task completion and
any necessary release and gripper retraction are finished. Include a brief
summary of what you observed. Use only tools present in the tool schema.

Camera names identify their views: camera0_rgb is the LEFT wrist camera,
camera1_rgb is the RIGHT wrist camera, and camera2_rgb, when present, is a
fixed GLOBAL view of the workspace. Use the global view for object locations,
the overall scene and transport planning; use the wrist views for close grasp
alignment and verification. Camera indices do not match robot indices:
robot0 is the right arm and robot1 is the left arm.
Both wrist cameras are rigidly attached to their grippers. Each lens looks
roughly along TCP +Z: the gripper's local forward direction toward the
fingertips and working area. Each camera is mounted behind the fingertips,
offset toward TCP -Y. These local directions rotate with the gripper;
they are not fixed world directions or image axes.
When choosing a grasp orientation, favor visibility of the contact area:
keep the camera-bearing side above lifted objects. For tool use, place the
camera-bearing side toward the tool's working end rather than its joined
handle. Choose this orientation before grasping;
do not rotate a secure grasp solely to improve the view.
Opposite grasp headings can share the same jaw-closing axis but put the
camera on opposite sides. Before choosing between headings 180 degrees
apart, check which side keeps the tool's working end and target visible.
Before adjusting position, cross-check ALL supplied camera views, including
the wrist view. Never infer grasp alignment from the global view alone:
apparent overlap can hide height or depth offsets. Resolve conflicting views
before concluding that the object is between the fingertip contact surfaces.

The operator provides these policy-axis directions using the fixed GLOBAL
view (camera2_rgb) as the viewpoint: +X runs along the tabletop toward the
viewer, toward the near side of the table; +Y runs toward the viewer's right
in that global view; +Z runs vertically upward, away from the tabletop.
Negative values of a displacement move in the opposite direction. These
are physical directions: upward in Z does not simply mean toward the top
of the image. Do not apply this image-direction convention to the moving
wrist-camera views. The global view has no metric camera-to-robot calibration;
these directions do not supply a pixel-to-metre scale or a shared coordinate
origin for the two arms. Use measured TCP feedback and visual changes to
refine estimates. Only rely on views actually supplied in the observation.

Check the images and measured state after execution to assess progress,
grasp stability, and task completion; a completed receipt is not proof of success.

The operator estimates the tabletop at z = 0.05 metres in policy coordinates.
This is approximate, not a calibrated collision boundary. Commanded z is
absolute TCP height, not clearance above the tabletop. Account for fingertips
and held objects below the TCP. Objects and support surfaces have their own heights. Geometric goal splitting does not provide collision avoidance.
\end{paperprompt}
\begin{paperprompt}{Shared Context | Direct-control force}
Drive control is enabled. For each arm named in targets, include left_force
or right_force to set its GRIPPER drive force, not the arm's force.
Use gripper drive settings in [0,30]; the minimum effective drive is approximately 8.
\end{paperprompt}

\subsection{Direct MLLM Baseline}
\label{sec:supp-direct-prompt}
\begin{paperprompt}{Direct MLLM | System prompt}
You control a bimanual UR5e robot. You receive camera images and measured TCP poses and gripper openings. Respond with exactly one tool call per turn and use only tools present in the tool schema.
\end{paperprompt}
\begin{paperprompt}{Direct MLLM | Direct-control tool}
Execute absolute TCP targets directly using the shared coordinate and angle conventions. Name only dimensions to change; omitted dimensions, including grippers, hold their observed values. Use move_eef for positioning, grasping, recovery, transport, and release. Explain the purpose and relevant grasp state in note.
\end{paperprompt}

\subsection{\method{} Interface}
\label{sec:supp-tandem-prompt}
\begin{paperprompt}{\method{} | System prompt}
You control a bimanual UR5e robot through a visual RDT controller. You receive
camera images and measured TCP poses and gripper openings. Use move_eef_rdt
for the final gripper closure that establishes a grasp. Respond with exactly one tool call per
turn and use only tools present in the tool schema.







RDT is more accurate within its training-data distribution, but may drift
or follow goals poorly outside that distribution. Use visual feedback to
correct its goals and recover its approach when needed. Direct control may
perform pre-grasp alignment (coarse or fine), stable transport, and recovery
under the conditions below. Prefer RDT for fine manipulation, including
precise alignment and grasping; this preference does not restrict direct
alignment. Only RDT may perform the final gripper closure that establishes a grasp.
While holding an object or tool, or when retention is uncertain, use RDT for
gripper opening and closing, including recovery adjustments. Direct control
may reposition the arm while preserving the gripper opening and drive.
Choose goal precision and corrections from current observations, measured
state, and the predicted endpoint, not a retry count. A visually well-supported
goal may use low noise_scale on the first attempt. Non-following alone proves
neither that your goal is correct nor that RDT is wrong: missing alignment or
other prerequisites, as well as an OOD scene, may explain it. Recheck feedback
after execution; lower noise does not guarantee less motion or success.

If move_eef is available, use it for these purposes:
- Pre-grasp alignment while not holding an object: direct control may perform
  both coarse positioning and precise alignment, including position correction,
  orientation adjustment, and the open-jaw approach, without prior RDT failures.
  Keep the jaws clear of the object. Prefer RDT for fine alignment when suitable;
  only the final closure that establishes the grasp must be handed to RDT.
- Recovery when observations show drift, a slipped grasp, or an unsuitable
  approach that warrants correction; no minimum number of failed calls is
  required. RDT has little or no training data for failed-state retreats and
  resets. Inspect the current object and gripper state, then use direct
  control to retreat or reposition for another RDT attempt and return to RDT.
  Direct reopening is allowed only when the gripper is confirmed empty.
  When recovering, prefer poses and approach motions that RDT actually reached
  earlier and that visual feedback showed were effective, to return to a
  previously workable state closer to RDT's familiar distribution. Aim to
  restore conditions suitable for RDT to continue, then hand control back to
  RDT, rather than merely reaching your estimated coordinates. Do not treat
  an unexecuted reference as a validated action. First check that the current
  object state and return path still make that recovery appropriate.
- Transport when visual observations confirm that the object is already
  stably held, without slipping. This does not require prior RDT failures.
  Maintain the established gripper opening and drive setting during the
  transfer; do not tighten the grasp with direct control. Continue to obey
  task-specific constraints, including any requirement to keep the object's
  base in contact with the table. If the grasp slips or becomes uncertain,
  stop transporting and reassess before recovery or another RDT attempt.
None of these purposes permits direct control to establish, squeeze, or force a
failed grasp. Prefer RDT for fine alignment; the grasp-establishing closure
is exclusively RDT's responsibility.




The global view is provided to you; the RDT model receives the two wrist
views and, when supported by the model, four tactile images.

[REFERENCE REVIEW]
Review the no-goal RDT proposal against the task, current images, and measured state.
Preserve the proposal's useful pose, approach, and action sequence when
supported by the observations, and correct only the identified mismatch.
Independent judgment does not require changing a suitable proposal.
No-goal proposals and goal-conditioned move_eef_rdt calls use the SAME RDT model
and weights; only the goal conditioning differs. The proposal uses the configured
RDT task instruction without a goal. No proposal action has executed yet.
Inspect both arms and both grippers; sampled endpoints do not show every
intermediate action.
If the proposal is appropriate, you may call accept_rdt with its proposal_id
to execute the cached complete chunk, not just the sampled endpoints, without
new RDT inference. Acceptance can control both arms and both grippers.
Use move_eef_rdt with explicit absolute targets when goal-conditioned execution
is appropriate. You may use the proposal's final sampled pose and gripper
opening as a starting point, correcting them as needed. This runs NEW RDT
inference conditioned on your goal; it does not replay the proposal chunk.
Alternatively use move_eef under the existing direct-control rules.
Prefer RDT for fine alignment; direct control may also perform fine alignment
and pose corrections. Only RDT may perform the final closure that establishes a grasp.
Explain your choice in note; note is not passed as the RDT instruction.
After execution, a new no-goal proposal is generated from fresh feedback for
the next turn.
\end{paperprompt}
\begin{paperprompt}{\method{} | Tool instructions}
[GOAL-CONDITIONED EXECUTION: move_eef_rdt]
Guide a visual RDT controller with approximate absolute TCP goals using the
shared coordinate and angle conventions in the system prompt. RDT uses its
images to correct your estimates, so the final pose can differ from your goal.
The four control units are right pose, right gripper, left pose, and left
gripper. Naming any pose axis enables that arm's entire six-dimensional
pose. Omitted position, angle and gripper fields are filled from fresh
measured feedback at the start of this call. Only fields explicitly named
in this call determine the control units selected under the policy below.

Naming any pose or gripper field selects that whole hand: RDT may adjust
its entire pose AND gripper opening/drive, even for a gripper-only call.
An entirely unnamed hand holds its measured pose, opening and drive for
each chunk. Naming both hands enables both. Named gripper targets guide
RDT's prediction rather than directly commanding the opening.

For models that output drive force, a gripper control unit includes opening
and device drive setting. When RDT controls a gripper, both come from RDT.
Do not supply a force field; it is not in this tool.

If this tool schema exposes rdt_instruction, you may provide a concrete
subtask shared by all internal chunks. If omitted or blank, RDT uses its
configured instruction, or the overall task instruction. If the field is
absent from the schema, omit it. The note explains your observations and
motion rationale; it is not the language instruction sent to RDT.

A planner splits distant goals; one full RDT action chunk executes per
subgoal. One tool call may consume several chunks, each consuming its number
of environment control points. LLM calls have a separate budget; each tool
also has chunk and time budgets. There is no automatic retry to force
convergence to your coordinates. The returned observation is the final
execution feedback. Receipts include predicted_last_action: the RDT chunk endpoint
before control-policy overrides, in absolute xyz metres, shared angles in degrees,
opening [0,1], and device drive (not the raw force residual). If overrides change
that endpoint, submitted_last_action shows the command sent instead. Neither is
measured arrival; compare with the final observation. Completed means the planned chunks executed, not exact
arrival, successful grasp, or task completion. Partial or not_executed
receipts explain which execution budget or validation prevented completion;
do not assume an unexecuted remainder has run.

[GOAL CONFIDENCE: noise_scale]
Include noise_scale with four values in [0,1]: right_pose, right_gripper,
left_pose, left_gripper. Pose covers position and orientation together;
gripper covers opening, not drive force.
Higher values indicate a more uncertain or approximate target; lower values
indicate a more precise target. Interface scale s specifies Gaussian
goal noise with position standard deviation 0.03*s metres per axis,
rotation-vector standard deviation 10*s degrees per component, and gripper
opening standard deviation 0.30*s in normalized [0,1] opening units.
Thus scale 1 means 3 cm per position axis, 10 degrees per rotation-vector
component, or 0.30 opening standard deviation; scale 0.5 halves these values.
The execution model receives the four scales directly. These are goal-noise
standard deviations, not hard motion limits or
expected execution errors. 
Select each scale from uncertainty in that goal: use higher values for
approximate targets and lower values for targets supported by the supplied
views and measured state. Low values are allowed on the first attempt;
there is no retry requirement or preferred high-noise range.
Judge pose and gripper separately. For example, a well-supported hold pose
may use low pose noise while an uncertain opening uses higher gripper noise.
A concrete coordinate or repeated non-following alone does not establish
confidence. Recheck the result after execution; lower noise may strengthen
closure guidance without reducing arm drift.
These values describe goal noise, not task-success probability or a guarantee
of exact following. All chunks share these values. They do not activate an
unspecified hand or override the selected output policy.

[DIRECT CONTROL: move_eef]
Direct TCP control for coarse or fine pre-grasp alignment,
recovery, or transport of an already stably held object, under the conditions
in the system prompt. Execute absolute targets
directly without RDT correction, using the shared coordinate and angle
conventions. Name only dimensions to change; omitted dimensions, including
grippers, hold their observed values. Prefer RDT for fine manipulation,
including precise alignment and grasping. Only RDT may perform the final
closure that establishes a grasp; do not establish or force a grasp with direct
control. While holding an object or tool, or when retention is uncertain,
preserve gripper opening and drive; use RDT for opening or closing, including
recovery adjustments. Explain the purpose and relevant grasp state in note.
\end{paperprompt}

\end{document}